\pdfoutput=1
\documentclass[]{fairmeta}

\usepackage{longtable}
\usepackage{algorithm}
\usepackage[noend]{algpseudocode}
\usepackage{bm}
\usepackage{xspace}
\usepackage{amssymb}
\usepackage{wrapfig}

\newcommand{\R}{\mathbb{R}}

\newcommand{\bca}{\textsc{BCA}\xspace}
\newcommand{\sla}{\textsc{SLA}\xspace}

\newcommand{\mS}{\mathbf{S}}
\newcommand{\mK}{\mathbf{K}}
\newcommand{\mQ}{\mathbf{Q}}
\newcommand{\tQ}{\tilde{\mQ}}
\newcommand{\mL}{\mathbf{L}}
\newcommand{\mH}{\mathbf{H}}
\newcommand{\mX}{\mathbf{X}}
\newcommand{\mY}{\mathbf{Y}}
\newcommand{\mO}{\mathbf{O}}
\newcommand{\mV}{\mathbf{V}}
\newcommand{\mA}{\mathbf{A}}
\newcommand{\mB}{\mathbf{B}}
\newcommand{\mC}{\mathbf{C}}
\newcommand{\mW}{\mathbf{W}}
\newcommand{\mP}{\mathbf{P}}
\newcommand{\mF}{\mathbf{F}}
\newcommand{\mT}{\mathbf{T}}
\newcommand{\mU}{\mathbf{U}}
\newcommand{\mI}{\mathbf{I}}
\newcommand{\mZ}{\mathbf{Z}}

\newcommand{\vq}{\bm{q}}
\newcommand{\vk}{\bm{k}}
\newcommand{\vv}{\bm{v}}
\newcommand{\va}{\bm{a}}
\newcommand{\vb}{\bm{b}}
\newcommand{\vc}{\bm{c}}
\newcommand{\vu}{\bm{u}}
\newcommand{\ve}{\bm{e}}
\newcommand{\vw}{\bm{w}}
\newcommand{\vx}{\bm{x}}
\newcommand{\vr}{\bm{r}}
\newcommand{\vo}{\bm{o}}
\newcommand{\vz}{\bm{z}}
\newcommand{\vxi}{\bm{\xi}}

\newcommand{\dk}{d_k}

\newcommand{\diag}{\mathrm{diag}}
\newcommand{\gO}{\mathcal{O}}

\newcommand{\transpose}{^{\top}}
\newcommand{\ip}[2]{\langle #1, #2 \rangle}
\newcommand{\hq}{\hat{\vq}}   %
\newcommand{\hk}{\hat{\vk}}   %
\newcommand{\hQ}{\hat{\mQ}}
\newcommand{\hK}{\hat{\mK}}

\newcommand{\dv}{d_v}
\newcommand{\tq}{\tilde{\vq}}
\newcommand{\valpha}{\bm{\alpha}}
\newcommand{\vlambda}{\bm{\lambda}}
\newcommand{\vG}{\bm{G}}
\newcommand{\vX}{\bm{X}}
\newcommand{\vY}{\bm{Y}}
\newcommand{\cumt}[2]{\bm{\Pi}_{(#1,\,#2)}}

\makeatletter
\g@addto@macro\normalsize{%
  \setlength\abovedisplayskip{9pt plus 2pt minus 3pt}%
  \setlength\belowdisplayskip{9pt plus 2pt minus 3pt}%
  \setlength\abovedisplayshortskip{5pt plus 3pt}%
  \setlength\belowdisplayshortskip{7pt plus 3pt minus 2pt}}
\makeatother
\crefname{algorithm}{Algorithm}{Algorithms}
\Crefname{algorithm}{Algorithm}{Algorithms}
\crefname{appendix}{Appendix}{Appendices}
\Crefname{appendix}{Appendix}{Appendices}
\crefname{equation}{Equation}{Equations}
\Crefname{equation}{Equation}{Equations}
\creflabelformat{equation}{#2#1#3}
\crefname{section}{Section}{Sections}
\Crefname{section}{Section}{Sections}
\crefname{subsection}{Section}{Sections}
\Crefname{subsection}{Section}{Sections}
\crefname{table}{Table}{Tables}
\Crefname{table}{Table}{Tables}
\crefname{figure}{Figure}{Figures}
\Crefname{figure}{Figure}{Figures}

\title{BCA: Bidirectional Causal Attention}

\author[]{Bailin Wang}
\author[]{Chong Wang}

\affiliation[]{MRS Research at Meta}

\abstract{%
Bidirectional attention contextualizes each token by the whole sequence, while causal attention makes generation efficient through KV cache reuse. A standard causal attention model computes each key and value once, from its left context, and every later query reuses them: they are shared across queries in training and read from a \emph{frozen} KV cache in decoding. What keeps the two apart is this reuse, not causality per se. Causality constrains only the query at each step, not the KV cache it reads, so an earlier cached key may absorb its right context---the tokens observed after it up to the current query. We identify this underexplored capability as \textbf{bidirectional decoding}. Existing approaches either lack it, restricting bidirectional context to a fixed input or abandoning left-to-right generation, or realize it only by re-encoding the prefix at every step, forgoing KV cache reuse. We introduce Bidirectional Causal Attention (\bca{}), which realizes it natively with an efficient \emph{self-updating cache}. It encodes each key's right context with a segmental linear attention, and linearity lets every key draw on the prefix states of a single causal scan. Central to \bca{} is \emph{attention folding}, which rewrites each key's right-context contribution to the attention score as a dot product of query and key features. \bca{} is thus standard attention with a few additional dimensions, through which a query matches each earlier key on its right context; with zero right-context values, it reduces exactly to full attention. As a result, training is one scan followed by one attention pass, and decoding keeps cache updates append-only, with one forward pass per token: each key is stored once, yet the key it presents keeps absorbing right context.

With our dedicated kernels, \bca{} has training step times comparable to standard attention on the same local--global backbone, at both 4K and 128K context. On a compute-optimal ladder from $3\times10^{18}$ to $10^{21}$ FLOPs, full attention needs $15$--$26\%$ more compute to match \bca{}'s loss, and \bca{} significantly improves long-context performance on RULER up to 128K. We also design a diagnostic retrieval task, a reversed needle-in-a-haystack that states each value before its key, on which standard causal attention is less accurate than on the conventional key-before-value format, whereas \bca{} mitigates this gap.%
}

\correspondence{Bailin Wang at \email{bailin@meta.com}}

\begin{document}

\maketitle

\begin{figure*}[h!]
\centering
\begin{subfigure}[b]{0.56\textwidth}
  \centering
  \includegraphics[width=\linewidth]{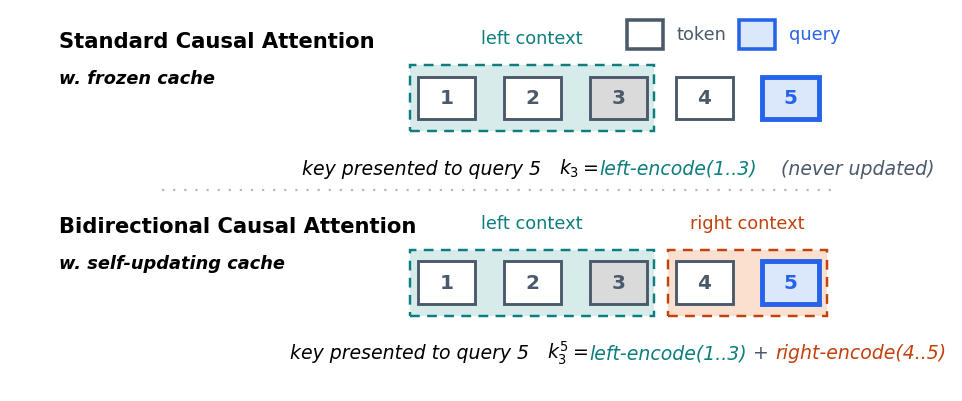}
  \caption{Bidirectional context via a self-updating cache.}
  \label{fig:teaser-a}
\end{subfigure}\hfill
\begin{subfigure}[b]{0.40\textwidth}
  \centering
  \includegraphics[width=\linewidth]{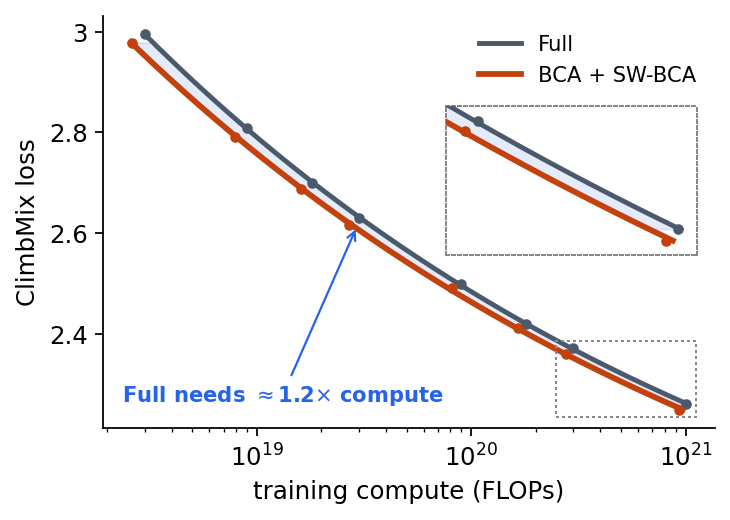}
  \caption{Loss vs.\ compute.}
  \label{fig:teaser-b}
\end{subfigure}
\caption{\textbf{\bca{} at a glance.} (a) In standard causal attention, the key an
earlier token presents is its frozen cached key (left context only); in \bca{}
it also incorporates the right context observed so far, while the cache stays
append-only---a self-updating cache. (b) On a compute-optimal ladder, Full attention needs
${\approx}1.2\times$ the compute to match the loss of \bca{} $+$ SW-\bca{} (ClimbMix loss vs.\
training FLOPs).}
\label{fig:teaser}
\end{figure*}

\section{Introduction}
\label{section:intro}

Bidirectional attention and causal attention are two largely separate families of sequence models with complementary strengths. Bidirectional attention, as in BERT~\citep{devlin2019bert}, contextualizes each token by the whole sequence, which makes it the standard choice for representation learning. Causal attention, as in GPT~\citep{brown2020gpt3}, restricts each token to its left context, which makes generation efficient: training processes all positions in one masked pass, and decoding reuses a cache. A natural goal is to combine them \emph{natively}: keep parallel training and cached left-to-right decoding while adding bidirectional contextualization.

In practice the two remain separate because of the \emph{frozen cache}. A causal model computes each position once from its prefix, so training shares that work across queries and decoding reuses it from the cache; a cached token then never sees the tokens to its right that are observed after it, its \emph{right context} (positions $i < s \le t$ for a token at $i$ and a query at $t$; \cref{fig:teaser}). Standard causal attention therefore might struggle to disambiguate a cached \emph{bank} by a later \emph{check}. Revisiting earlier tokens at every new query would undo that reuse, but this is an architectural cost, not a limit imposed by causality: causality constrains the \emph{query} at step $t$, not the \emph{keys} it reads, so an earlier key may use its observed right context without looking beyond $t$. We call generation that exploits this \textbf{bidirectional decoding}: when \emph{check} arrives, the key presented for \emph{bank} incorporates it.

Fixed-context methods restrict where bidirectional contextualization occurs: encoder--decoder models~\citep{vaswani2017attention,raffel2020t5,lewis2020bart}, prefix-LMs~\citep{dong2019unilm,tay2023ul2} and fill-in-the-middle~\citep{bavarian2022fim} apply it only to a supplied or designated context, which the generated tokens never join. Permutation and diffusion methods change the conditioning or the generation procedure: XLNet~\citep{yang2019xlnet} permutes the prediction order, yet within any one order each representation is computed once, and masked diffusion language models~\citep{sahoo2024mdlm,nie2025llada} attend bidirectionally but give up left-to-right generation and its KV cache. Re-encoding obtains the contextualization and stays causal, since nothing used to predict step $t$ depends on tokens beyond $t$, but rewrites earlier representations: encoder-only next-token prediction~\citep{ewer2024entp} recomputes bidirectional attention over the prefix for every generated token, at $\gO(n^2)$ representation updates, and sleep~\citep{lee2026sleep} amortizes this by periodically refining only the most recent window's cache with extra bidirectional passes, so a key absorbs later context only within its own window. None of them keeps an append-only cache while letting every earlier key absorb all of its right context.

\begin{wrapfigure}{r}{0.40\textwidth}
\centering
\vspace{-12pt}
\includegraphics[width=0.38\textwidth,trim=12 16 22 12,clip]{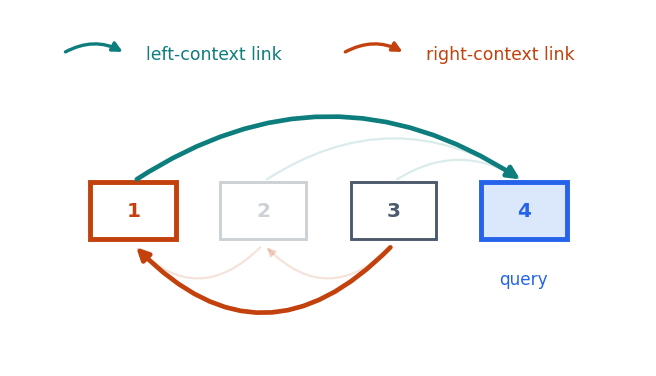}
\vspace{-0.5\baselineskip}
\caption{Left-context links point into a query (token $4$ pools
$\{1,2,3\}$); right-context links point into an \emph{earlier} token. \bca{} adds
the latter, forming the highlighted path $3\!\to\!1\!\to\!4$---one no standard
causal attention has at any depth. Node $1$ is the key token $1$ presents to the
query, so $3\!\to\!1$ encodes token $3$'s context into that key, not a change to
token $1$'s own state.}
\label{fig:compgraph}
\vspace{-12pt}
\end{wrapfigure}

What is missing is a \textbf{self-updating cache}, which lets the key presented for an earlier token incorporate newly observed right context. \Cref{fig:compgraph} shows what this changes in attention: query 4 can match token 1 using information supplied by token 3, because their interaction is attached to the key presented for token 1. A standard causal stack can combine tokens 1 and 3 only inside a later token's representation. To illustrate the difference, we design a value-before-key retrieval task (e.g., ``555-0142 is the number for Dr.\ Patel's office''), which requires what we call \emph{reverse induction}. Standard causal attention handles the usual key-before-value retrieval, presumably through induction heads~\citep{olsson2022context}, but we find that it struggles when the value comes first, especially at long context. With a self-updating cache, the key presented for the value absorbs the later key, so the query can match the value directly, and \bca{} mitigates this gap (\cref{subsec:revniah}).

We introduce \textbf{Bidirectional Causal Attention (\bca{})}, which encodes each key's right context with \emph{segmental linear attention (\sla{})}. Each key queries a linear attention~\citep{katharopoulos2020transformers,gla} over the tokens that follow it, up to the current query, and adds the resulting read, its right-context term, to its left-context key. We motivate this form by asking how an earlier token's representation changes when it can attend to later tokens (\cref{appendix:firstorder}). Linearity lets us recover each segmental state from two \emph{shared-prefix states}, so one causal scan serves all keys. \bca{} updates this shared state in closed form, rather than by the online gradient steps of test-time training models~\citep{sun2024ttt,behrouz2024titans,tandon2025ttt}.

Central to \bca{}'s efficiency is \emph{attention folding}, which factors the right-context score into a dot product between query and key features. \bca{} is therefore standard attention with a few additional dimensions that let a query match an earlier key on its right context; with zero \sla{} values, it reduces exactly to full attention. The folded form thus lets \bca{} add bidirectional contextualization while keeping the efficiency of causal attention: training uses one shared scan followed by an attention pass, and during decoding each query combines fixed cached features with the current shared state, keeping the cache \textbf{append-only}.

We evaluate \bca{} on Delphi~\citep{held2026delphi}, a compute-optimal dense ladder from $3\times10^{18}$ to $10^{21}$ FLOPs built on the Marin recipe~\citep{marin2025}, applying it to both the global and the sliding-window layers (SW-\bca{}) of a local--global backbone. \bca{} reaches the loss of full attention with substantially less compute: full attention needs $15$--$26\%$ more compute to match it, a compute efficiency of $1.15$--$1.26\times$ across in-distribution ClimbMix validation~\citep{diao2025climb} and out-of-domain Paloma~\citep{Magnusson2023PalomaAB}. On RULER~\citep{hsieh2024ruler}, \bca{} significantly improves long-context performance up to 128K context. On the same local--global backbone, \bca{} and standard attention have comparable end-to-end training step times at 4K and 128K, with higher peak GPU memory for \bca{} (\cref{subsec:kernelbench}).

\begin{samepage}
Our contributions are:
\begin{itemize}
\item We identify \emph{bidirectional decoding}, in which earlier tokens' presented keys keep absorbing later observed context during causal generation: a capability that causality permits but that has remained impractical because of its cost.
\item We introduce \bca{}, whose shared-prefix form folds right-context encoding into additional query and key dimensions of standard attention. This enables parallel training and decoding with an append-only cache and one forward pass per generated token, without re-encoding earlier tokens.
\item We show compute-efficiency gains of $1.15$--$1.26\times$ over full attention and improved long-context performance up to 128K, supported by our dedicated training kernels.
\item We design a reversed needle-in-a-haystack task that tests \emph{reverse induction}, value-before-key retrieval. Standard causal attention is less accurate on it than on the conventional key-before-value task, and \bca{} mitigates this gap.
\end{itemize}
\end{samepage}

\section{Bidirectional Causal Attention}
\label{section:method}

\bca{} lets the key presented for an earlier token incorporate right context
observed through the current query. We study this construction for keys, and the
same segmental read can be used to contextualize values.

Implemented naively, \bca{} would cost far more than attention. Each key has
its own segment of right context, so it needs its own state, and every new
token must update the state of every earlier key. The right-context term would
also form a new key for every query--key pair, so it could not directly reuse
efficient attention kernels or the KV cache. In this section, we model the
right context with a segmental linear attention (\cref{subsec:sla}) and show
how its linearity removes both costs: one scan is shared across all keys
(\cref{subsec:prefixdiff}), and the \sla{} computation is fused into standard
attention (\cref{subsec:folding}). We then add gating to the \sla{} state to
further improve expressivity (\cref{subsec:gating}), present the training and
decoding algorithms (\cref{subsec:kernels}), and describe the design choices
for a \bca{} Transformer (\cref{subsec:localglobal}).

\subsection{Segmental linear attention}
\label{subsec:sla}

\begin{figure*}[t]
\centering
\includegraphics[width=\textwidth,trim=0 15 0 8,clip]{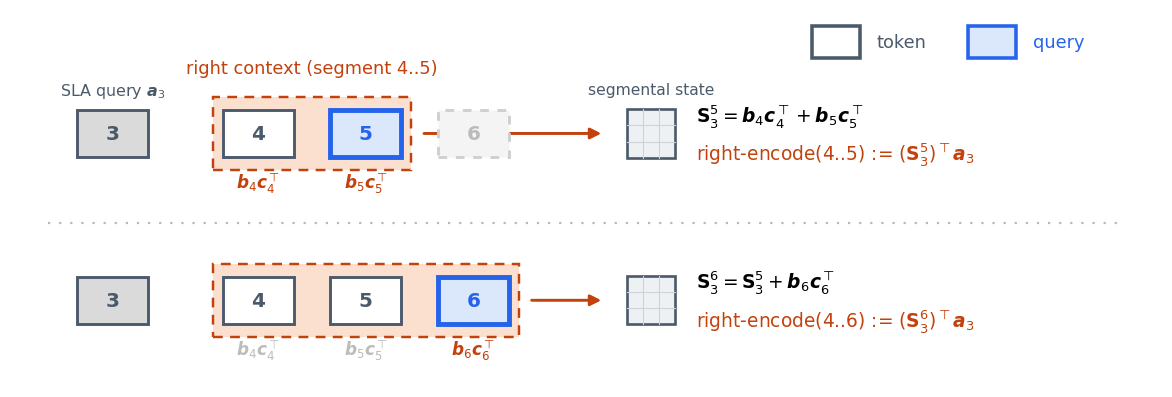}
\caption{\textbf{Segmental linear attention (SLA).} For key $i=3$, a linear
attention runs over its right-context segment $(3, t]$: each later token $s$
contributes a rank-one write $\vb_s \vc_s\transpose$ to the segmental state
$\mS_3^{t}$, and the key reads the right-context term
$\vr_3^{t} = (\mS_3^{t})\transpose \va_3$. As the query $t$ advances, the state updates recurrently by one
write ($\mS_3^{6} = \mS_3^{5} + \vb_6 \vc_6\transpose$), $\gO(1)$ per token.}
\label{fig:sla}
\end{figure*}

A query at position $t$, with query vector $\vq_t \in \R^{\dk}$, attends over keys
$i \le t$, whose key vectors $\vk_i \in \R^{\dk}$ were computed from their own
left context. The tokens $i < s \le t$ are the \emph{right context} of key $i$.
\bca{} presents to query $t$ the key
\begin{equation}
\vk_i^{t} = \vk_i + \vr_i^{t}, \qquad
\vr_i^{t} := (\mS_i^{t})\transpose \va_i
= \sum_{i < s \le t} \ip{\va_i}{\vb_s}\, \vc_s, \qquad
\mS_i^{t} = \sum_{i < s \le t} \vb_s \vc_s\transpose \in \R^{r \times \dk},
\end{equation}
where the \emph{right-context term} $\vr_i^{t} \in \R^{\dk}$ is the read of a
\emph{segmental linear attention} (\sla{}) over the segment $(i, t]$. Key $i$
issues an \emph{\sla{} query} $\va_i \in \R^{r}$, and each token $s$ in the
segment contributes an \emph{\sla{} key} $\vb_s \in \R^{r}$ and an \emph{\sla{}
value} $\vc_s \in \R^{\dk}$. The direction is reversed from standard
attention: the earlier token queries, and the later tokens supply keys and
values. \Cref{appendix:firstorder} motivates this form by asking how an earlier token's
representation changes when it can attend to later tokens. Since $\vr_i^{t}$ uses no token beyond $t$, \bca{} stays causal.
\Cref{fig:sla} illustrates how the read's state advances for one
segment. In the \emph{segmental recurrent form},
$\mS_i^{t} = \mS_i^{t-1} + \vb_t \vc_t\transpose$ with $\mS_i^{i} = \bm{0}$, so
the key presented for token $i$ changes as each new token arrives. Maintained
naively, the recurrence keeps one state per key position and must update
every earlier state when a token arrives: $\gO(t)$ state updates at step $t$,
and $\gO(n^2)$ over a sequence of $n$ tokens. \Cref{subsec:prefixdiff}
removes this cost.

\subsection{Shared-prefix form}
\label{subsec:prefixdiff}

The cost comes from treating the $\gO(n^2)$ segments $(i, t]$ independently,
each with its own segmental state $\mS_i^{t}$. We find that linearity removes
this cost. Because the state is a sum of writes, every segmental
state is the difference of two prefix states,
\begin{equation}
\label{eq:shared-prefix}
\mS_i^{t} = \mS_t - \mS_i,
\qquad
\mS_t = \sum_{s \le t} \vb_s \vc_s\transpose \in \R^{r \times \dk},
\end{equation}
where the prefix state $\mS_t$ holds all writes up to position $t$. The
$\gO(n^2)$ segmental states are thus determined by only $n$ prefix states,
shared by every segment, so none of them needs to be materialized. For
example, when a new token $t+1$ is generated, all segments $(i, t+1]$ advance
at once: a single update,
$\mS_{t+1} = \mS_t + \vb_{t+1} \vc_{t+1}\transpose$, determines every extended
segment through \cref{eq:shared-prefix}, and no per-segment state is stored or
recomputed. Over a full
sequence, one causal scan computes the prefix states that determine every segmental
state, with $\gO(n)$ state updates. (With gating, the earlier prefix state is
first carried to position $t$ by the gate's cumulative transition; see
\cref{subsec:gating}.) In the next subsection we show how this form leads to an
algorithmic fusion of \sla{} and attention, which we term \emph{attention
folding}: it converts the reads of these prefix states into vectors computed
once per query and key.

\subsection{Attention folding}
\label{subsec:folding}

Substituting the shared-prefix form (\cref{eq:shared-prefix}) into the
attention score splits the right-context term into a query part and a key part.
For query $t$ and key $i$,
\begin{equation}
\mathrm{score}_{t,i} = \ip{\vq_t}{\vk_i^{t}}
= \ip{\vq_t}{\vk_i} + \va_i\transpose \mS_t \vq_t
- \va_i\transpose \mS_i \vq_t.
\end{equation}
The segmental state $\mS_i^{t}$ depends on both $i$ and $t$, but each prefix
state depends on one position only, so each right-context term factors into a
vector that depends on the query and one that depends on the key.
As a result, the query half reassociates,
$\va_i\transpose \mS_t \vq_t = \ip{\va_i}{\mS_t \vq_t}$, so the
\emph{query-side read} $\vu_t = \mS_t \vq_t \in \R^{r}$ is one $r$-vector per
query. The key half is $\va_i\transpose \mS_i \vq_t = \ip{\vz_i}{\vq_t}$, where
$\vz_i = \mS_i\transpose \va_i \in \R^{\dk}$, the \emph{key-side read},
depends on $i$ alone, so it is subtracted from the key once, when token $i$
is written. Both come off the same prefix scan (\cref{subsec:prefixdiff}).
Stacking the query terms gives the \emph{folded query} and stacking the key
terms gives the \emph{folded key},
\begin{equation}
\label{eq:fold}
\hq_t = [\,\vq_t \,;\, \vu_t\,] \in \R^{\dk + r}, \qquad
\hk_i = [\,\vk_i - \vz_i \,;\, \va_i\,] \in \R^{\dk + r}, \qquad
\mathrm{score}_{t,i} = \ip{\hq_t}{\hk_i}.
\end{equation}
The plain fold thus changes standard attention in two ways. The key-side read is
absorbed into the key, which becomes $\vk_i - \vz_i$, and $r$ dimensions are
added for the match between the query-side read $\vu_t$ and the \sla{} query
$\va_i$. The folded score is a dot product at width $\dk + r$, with the original
softmax scale $1/\sqrt{\dk}$; with zero \sla{} values
($\vc = \bm{0}$, hence $\vr_i^{t} = \bm{0}$) \bca{} reduces exactly to full
attention. The plain fold is thus standard attention with the head widened by
$r$ right-context dimensions.

The folded form offers two insights into \bca{}. First, it supports
FlashAttention-style training~\citep{dao2022flashattention,dao2024flashattention2}
at the widened head dimension and append-only decoding, since the right-context
contribution enters through the query side ($\vu_t$) (\cref{subsec:kernels}). Second, it
clarifies the additional expressivity of \bca{}. Through the $r$ added dimensions, a
query matches each key on what the tokens after it have written, which a causal
key, fixed when it is written, cannot express.

\subsection{Gating choice}
\label{subsec:gating}

To make the right-context channel more expressive, we introduce learned gating
into its state transition. This allows the model to control which information
is retained and how the state is updated as new tokens arrive. Such mechanisms
have proved effective in improving the quality of linear-attention models,
including GLA~\citep{gla} and DeltaNet~\citep{yang2024deltanet}. We consider
their vector gate and delta rule.\footnote{The vector gate acts
along the \sla{} value dimension; the delta rule acts along the \sla{}
key dimension $r$.}

Specifically, both can be applied to a low-rank form of the \sla{}
values: $\vc_s \in \R^{m}$ with $m < \dk$, mapped to key space by a learned
basis $\mB \in \R^{m \times \dk}$. The state becomes $\mS_t \in \R^{r \times m}$
and the bidirectional key $\vk_i^{t} = \vk_i + \mB\transpose \vr_i^{t}$ with
$\vr_i^{t} \in \R^{m}$; in the score, $\mB$ moves to the query,
$\tq_t = \mB \vq_t \in \R^{m}$. The derivation in
\cref{subsec:prefixdiff,subsec:folding} is the case $m = \dk$, $\mB = \mI$.
As we show below, gating adds width to the fold, so the low-rank form is
needed to keep the folded head narrow enough for efficient attention kernels.

Our choice between the vector gate and the delta rule comes down to
efficiency. Both keep the
shared-prefix form and fold into standard attention (\cref{table:folding}),
but at very different widths: the vector gate adds one block of width $m$, the
\sla{} value dimension, for a folded width of $\dk + r + m$, whereas our
delta-rule construction needs $\dk + r + r^2 m$ and requires every transition
to be invertible. At our sizes ($\dk = 128$, $r = 8$, $m = 32$) that is $168$
against $2{,}184$, a $13\times$ wider head. Width matters because the folded
head runs as standard attention, and a $13\times$ wider head is much harder to
fuse into attention kernels built for standard head widths. We therefore use the vector gate (GLA): it
adds learned retention while keeping the folded head compact. In our early
experiments, it also performs better than plain (ungated) \sla{}.

\begin{table}[t]
\centering
\small
\renewcommand{\arraystretch}{1.3}
\begin{tabular*}{\textwidth}{@{\extracolsep{\fill}}l l l l l@{}}
\toprule
transition & state size & state update & shared-prefix form of $\mS_i^{t}$ & folded width \\
\midrule
identity (plain) & $r \times \dk$ & $\mS_t = \mS_{t-1} + \vb_t \vc_t\transpose$ & $\mS_t - \mS_i$ & $\dk + r$ \\
vector gate (GLA) & $r \times m$ & $\mS_t = \mS_{t-1} \diag(\valpha_t) + \vb_t \vc_t\transpose$ & $\mS_t - \mS_i \diag(\cumt{i}{t})$ & $\dk + r + m$ \\
delta rule (DeltaNet) & $r \times m$ & $\mS_t = \mT_t \mS_{t-1} + \beta_t \vb_t \vc_t\transpose$ & $\mS_t - \cumt{i}{t} \mS_i$ & $\dk + r + r^2 m$\textsuperscript{\dag} \\
\bottomrule
\end{tabular*}
\par\smallskip
{\footnotesize\raggedright \textsuperscript{\dag}The construction requires invertible transitions
(\cref{appendix:folding}).\par}
\caption{\textbf{\sla{} state transitions and their folding widths.} $r$ is the
\sla{} key dimension and $m < \dk$ the low-rank \sla{} value dimension of the gated
transitions (\cref{subsec:gating}). All three transitions keep the
shared-prefix form and fold \bca{} back into standard attention, but at
different head widths: the identity and vector gate stay compact, while the
delta rule's matrix-valued transition widens the fold---hence we use the vector
gate. Cumulative transition $\cumt{i}{t} = \prod_{i < s \le t} \valpha_s$
(elementwise) for the vector gate; $\cumt{i}{t} = \mT_t \cdots \mT_{i+1}$ with
$\mT_t = \mI - \beta_t \vb_t \vb_t\transpose$ for the delta rule.}
\label{table:folding}
\end{table}

\paragraph{Vector gate.}
The vector gate acts on the \sla{} value dimension, and its fold adds a third
block of the same width $m$ (\cref{appendix:folding}); the low-rank values keep
this block narrow.

Each token decays the state per value channel before writing,
$\mS_t = \mS_{t-1} \diag(\valpha_t) + \vb_t \vc_t\transpose$ with
$\valpha_t \in (0, 1]^{m}$ and decay rate $\vlambda_t = -\log \valpha_t$. With
the cumulative transition $\cumt{i}{t}$ of \cref{table:folding}, the
right-context contribution to the score becomes
\begin{equation}
\ip{\tq_t}{\vr_i^{t}} = \ip{\va_i}{\vu_t} - \ip{\cumt{i}{t} \odot \tq_t}{\vz_i},
\qquad
\vu_t = \mS_t \tq_t \in \R^{r}, \quad \vz_i = \mS_i\transpose \va_i \in \R^{m}.
\end{equation}
Because $\cumt{i}{t}$ depends on both positions, $\vz_i$ can no longer be
subtracted from the key. The cumulative transition admits query-side and
key-side factors, $\cumt{i}{t} = \vX_t \odot \vY_i$, giving a third folding
block of width $m$:
\begin{equation}
\label{eq:fold-gla}
\hq_t = [\,\vq_t \,;\, \vu_t \,;\, -\vX_t \odot \tq_t\,], \qquad
\hk_i = [\,\vk_i \,;\, \va_i \,;\, \vY_i \odot \vz_i\,] \in \R^{\dk + r + m}.
\end{equation}
Our kernels evaluate these factors locally for numerical safety
(\cref{subsec:kernels}). \Cref{appendix:folding} gives the full derivations,
including the delta-rule construction and the choice of factors.

\subsection{Efficient training and decoding}
\label{subsec:kernels}

Training and decoding evaluate the same folded score using the query-side read
$\vu_t$ and the key-side read $\vz_i$ (\cref{eq:fold,eq:fold-gla}), both
provided by one scan over the shared prefix states. We first describe decoding,
then training and the tiling strategy that makes the folding of gated \sla{} efficient.

\paragraph{Decoding.}
At step $t$, \bca{}
(i) updates the shared state with the new token,
$\mS \leftarrow \mS \diag(\valpha_t) + \vb_t \vc_t\transpose$; (ii) computes
that token's key-side quantities and appends them to the cache next to its key and
value: the \sla{} query $\va_t \in \R^{r}$, $\vz_t = \mS\transpose \va_t \in
\R^{m}$, and the cumulative decay rate
$\bm{\Lambda}_t = \sum_{s \le t} \vlambda_s \in \R^{m}$; and (iii) reads the
current state, $\vu_t = \mS \tq_t$, and attends to the cache with
\begin{equation}
\mathrm{score}_{t,i} = \ip{\vq_t}{\vk_i} + \ip{\vu_t}{\va_i}
- \ip{\cumt{i}{t} \odot \tq_t}{\vz_i},
\qquad \cumt{i}{t} = \exp(\bm{\Lambda}_i - \bm{\Lambda}_t),
\end{equation}
so only relative decays, all in $(0, 1]$, are exponentiated. In a standard KV
cache, the entry written for token $i$, $(\vk_i, \vv_i)$, is exactly what every
later query reads: the cache is \emph{frozen}. \bca{} separates what is stored
from what is presented. Its stored entries
$(\vk_i, \vv_i, \va_i, \vz_i, \bm{\Lambda}_i)$ are likewise written once. At read time, query $t$ evaluates the score of the
contextualized key $\vk_i^{t}$ from the fixed cache entry, its read of the
current shared state, and the relative decay. The cache is therefore \emph{append-only} in what it stores and
self-updating in what it presents. The state update costs
$\gO(1)$ per token regardless of context length; only attention grows with
context, $\gO(t)$ at step $t$ as in standard decoding, with $r + m$ extra
dimensions per score. The cache grows by $r + 2m$ values per token and KV head ($72$ at
$r = 8$, $m = 32$, against $256$ for the key and value).

\paragraph{Training.}
Training evaluates the same computation in parallel over positions. It uses one
chunked causal scan to compute the shared prefix states and supply both reads
for all positions, at cost linear in the sequence length. The attention pass streams folded score tiles and updates the softmax online,
as in FlashAttention~\citep{dao2022flashattention,dao2024flashattention2}, with memory linear in sequence
length. For the folding of plain \sla{},
this pass is a standard FlashAttention call on $\hQ = [\mQ \,|\, \mU]$ and
$\hK = [\mK - \mZ \,|\, \mA]$ at width $\dk + r$, whose backward splits by block
and continues through the scan. Training and decoding thus compute the same
folded scores.

\paragraph{Tiling strategy.}
Algebraically, the folded queries and keys permit a FlashAttention-style
computation, whose tile sizes can be tuned to increase data reuse and
arithmetic intensity. The transition factors, however, introduce a numerical
constraint: global exponential factors can overflow, and local computations
involving positive exponents require a bounded cumulative decay span. This
favors small numerical tiles, which alone would limit arithmetic intensity.

We therefore separate the numerical tiling from the grouping used for
efficient computation. In the forward, \emph{two-level computation} combines
larger attention tiles with $16$-token numerical tiles. The smaller tiles
control exponential ranges while the larger tiles support efficient attention
computation. A pair in separated numerical tiles factors into retentions in
$(0, 1]$, and a pair within one numerical tile uses a balanced factorization
whose magnitudes the rate cap bounds. In the backward, \emph{hierarchical grouping} collects query--key
pairs that share a boundary, allowing bounded transition factors to be reused
across large batched GEMMs. Pairs within the diagonal band use local two-level
computation. Together, these strategies retain small numerical tiles while
enabling larger computational groups. \Cref{appendix:kernels} provides the
algorithms and the two factorization cases. \Cref{subsec:kernelbench} measures
the resulting runtime and memory across contexts.

\subsection{\bca{} Transformer models}
\label{subsec:localglobal}

We instantiate a \bca{} model by replacing standard attention with \bca{} in a
Transformer. Beyond this drop-in replacement, a \bca{} Transformer involves the
following design choices.

\paragraph{Sliding-window \bca{}.}
Analogous to sliding-window attention (SWA)~\citep{child2019swa} for full attention, we propose
\emph{sliding-window \bca{}} (SW-\bca{})---\bca{} on a local (windowed) layer rather than a
global one. On a local layer, query $t$ attends
only to key positions $t - w < i \le t$; because every right-context position
$i < s \le t$ then also lies inside the window, the right context needs no horizon
of its own, and the same shared-prefix scan (\cref{subsec:prefixdiff}) still
produces it, since the prefix difference cancels every write up to $i$. Like SWA,
SW-\bca{} retains the latest $w$ cache entries. Each new token appends an entry,
and the oldest entry is evicted as the window advances, while every key in the
window is still presented with its right context.

\paragraph{Position encoding.}
We follow local--global models~\citep{yang2025nope}: global \bca{} layers
use no explicit positional encoding (NoPE), while local \bca{} layers use rotary embeddings~\citep{su2024rope} (RoPE) on
$\vq_t$ and $\vk_i$. In both, the \sla{} query, key and value and the projected
query $\tq_t$ are unrotated.

\paragraph{Right-context gate.}
We find it better to introduce the right context \emph{gradually} over training
rather than at full strength from the start. We do this with a weakly initialized
\emph{right-context gate}\footnote{If key $i$ could attend to its right
context, as in a bidirectional layer (\cref{appendix:firstorder}), its output
would change by a correction scaled by
$\mathcal{Z}_i^{\mathrm{right}} / \mathcal{Z}_i^{\mathrm{all}}$ (\cref{eq:fo-split}), the share of
its attention mass that falls on the right context. The linear \sla{} read
omits this factor to stay foldable; the gate restores a learned per-head
version of it.}: a learned
scalar per KV head,
$\eta = \eta_{\max}\, \sigma(\theta) \in (0, \eta_{\max})$, that scales the
right-context match in the score,
\begin{equation}
\label{eq:gate-score}
\mathrm{score}_{t,i} = \ip{\vq_t}{\vk_i}
+ \eta\, \ip{\tq_t}{\vr_i^{t}},
\end{equation}
where $\vq_t$ and $\vk_i$ include RoPE on local layers,
$\tq_t = \mB \vq_t^{\mathrm{raw}}$ comes from the unrotated query, and
$\vr_i^{t}$ is formed from the base \sla{} values $\vc_s$. As a per-head
constant, $\eta$ folds into the \sla{} value projection
($\vc_s \leftarrow \eta\, \vc_s$) and leaves the fold of \cref{subsec:folding}
unchanged. We use $\eta_{\max} = 0.5$ and
initialize $\eta = 0.02$, so training starts close to full attention and learns
how much right context each head admits (\cref{table:bca-hparams}).

\paragraph{Decay initialization and capping.}
Each head's base decay is initialized at its own timescale, spreading heads
from short- to long-range retention (\cref{appendix:ladder}). On top of it, the
decay rates are data-dependent and per channel (\cref{subsec:gating}), and are
soft-capped per token, which bounds them and keeps the cumulative
transition---and the fused kernels---numerically safe.

\section{Experiments}
\label{section:experiments}

We first describe a compute-optimal scaling ladder following
Delphi~\citep{held2026delphi} and our baselines (\cref{subsec:setup,subsec:baselines}), and evaluate
value-before-key retrieval on a diagnostic task, reverse induction (\cref{subsec:revniah}). We then
measure the scaling benefit of \bca{} as a compute-efficiency gain over full attention
(\cref{subsec:main}), and evaluate extrapolation beyond the 4K pretraining length and performance
after training at 128K (\cref{subsec:longctx}). We also measure runtime and peak
GPU memory for the attention kernel and the full training step (\cref{subsec:kernelbench}).

\subsection{Scaling ladder and compute efficiency}
\label{subsec:setup}

\paragraph{Scaling ladder.}
We adopt the dense ladder of Delphi~\citep{held2026delphi}: eight Qwen3-architecture models
with full attention in every layer (\emph{Full}), from $447$M to $3.4$B
parameters, trained at compute budgets from
$3\times10^{18}$ to $10^{21}$ FLOPs. Delphi's recipe maps each budget to a full
configuration---width, depth, batch size, training tokens and optimizer
settings---so the dense rungs are compute-optimal by construction. Following
Delphi, we train with AdamH (Adam with Hyperball)~\citep{wen2025hyperball}, a
variant of Adam~\citep{kingma2015adam} that keeps each projection matrix on the
norm sphere it was initialized on.
\Cref{appendix:ladder} lists the ladder. We evaluate on the
validation split of \emph{ClimbMix}~\citep{diao2025climb} (in-distribution)
and on \emph{Paloma}~\citep{Magnusson2023PalomaAB} ($16$ subsets), reporting
Paloma's \emph{macro} (unweighted mean over subsets) and
\emph{micro} (token-weighted) loss.

\paragraph{Compute efficiency.}
We use compute efficiency (CE)~\citep{mai2026thinking} as the main metric: the
training compute that Full would need to reach a model's loss, divided by that
model's own compute. We obtain the Full compute by fitting a scaling law
$L(C) = A\, C^{-\gamma} + E$ to the dense ladder per metric,
and inverting it at the model's loss. CE $= 1.2$ means Full needs $20\%$
more compute for the same loss.

\paragraph{FLOPs.}
We count training FLOPs in the conventional
way~\citep{kaplan2020scaling,hoffmann2022chinchilla,narayanan2021megatron}, charging attention
over all $n$ keys per query on global layers and $w$ on local layers, without
discounting the causal mask. For \bca{} models we also charge the right-context compute: the \sla{}
projections and the shared prefix scan and its reads. Delphi's IsoFLOP sweeps use this count, so its rungs are
compute-optimal under it; \cref{appendix:flops} gives details and reports causal-aware and
$6ND$ counts for completeness.

\definecolor{tokslate}{HTML}{4B5A6B}\definecolor{tokblue}{HTML}{2563EB}
\DeclareRobustCommand{\tokidx}[2][tokslate]{\tikz[baseline=(t.base)]\node[circle,fill=#1,text=white,
  inner sep=0.7pt,minimum size=1.15em,font=\scriptsize\sffamily\bfseries](t){#2};}
\begin{figure}[t]
\centering
\includegraphics[width=0.86\linewidth]{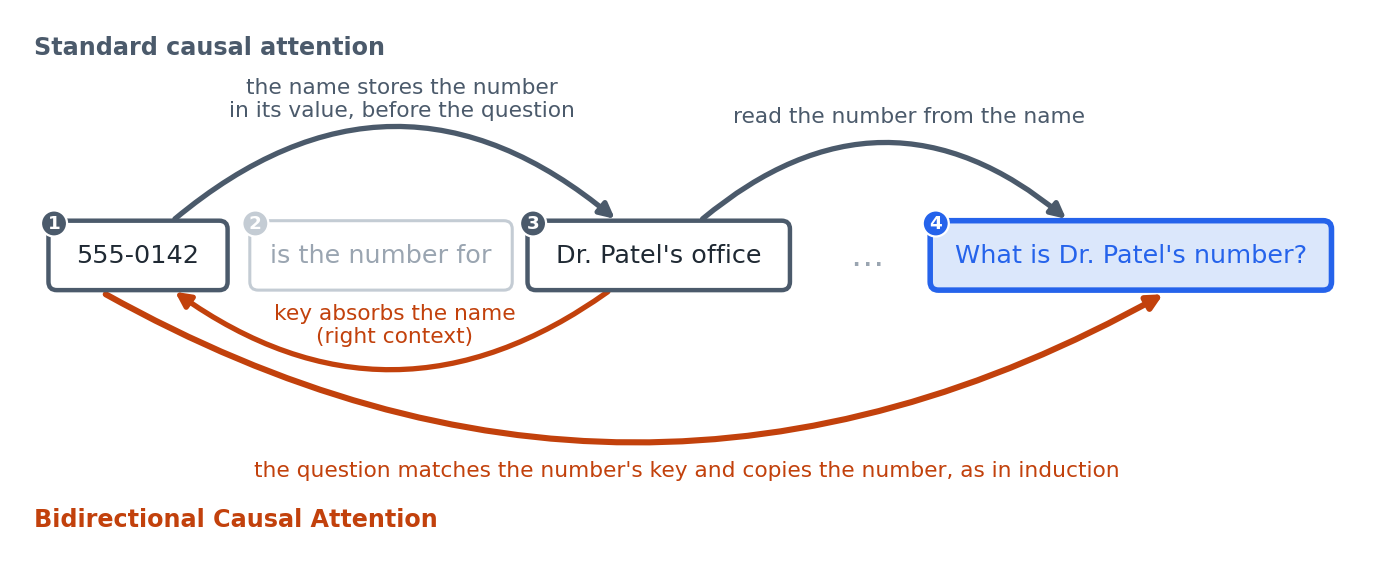}
\caption{\textbf{Value-before-key retrieval (reverse induction).} The number \tokidx{1} precedes the
name \tokidx{3}, and the query \tokidx[tokblue]{4} asks for the number by name; arrows show information
flow. Above, the number cannot encode the later name, so one causal route stores the number in the
name's value in advance; the query then matches the name and reads the number from the name's value,
not from the number itself. Below, \bca{} links the name to the number when the query arrives: the name
enters the number's key as right context, so the query matches the number directly, a single match as
in induction. On our
reversed NIAH, \bca{} $+$ SW-\bca{} is the most accurate model at every length (\cref{table:reverse-niah}).}
\label{fig:reverse-induction}
\end{figure}

\subsection{Baselines}
\label{subsec:baselines}

We first train the complete dense ladder, which serves as the baseline and
defines the scaling law for CE. Delphi selects the rungs from IsoFLOP sweeps of Full models, and we reuse
these configurations unchanged, including step counts and learning rates, for
every other model.\footnote{The ladder is therefore tuned for Full rather than
for the other models, which should favor Full.} We train three additional models on the same ladder. Each uses a hybrid backbone
with every fourth layer global, a local--global design widely
adopted in recent large-scale models~\citep{yang2025nope,reflection2026beam,thinkingmachines2026inkling}:
\begin{itemize}
\item \textbf{Full $+$ SWA}: full attention on global layers and sliding-window
attention on local layers; the hybrid baseline for both
\bca{} variants.
\item \textbf{\bca{} $+$ SWA}: \bca{} on global layers and sliding-window
attention on local layers.
\item \textbf{\bca{} $+$ SW-\bca{}}: \bca{} on both global and local layers; the
complete \bca{} model.
\end{itemize}
Positional encoding follows each model's attention structure. Full is the Delphi
ladder unchanged, with RoPE~\citep{su2024rope} on every layer. The three hybrids instead use no
positional encoding on the global layers and RoPE within the window on the local
layers, matching \bca{}'s design (\cref{appendix:ladder}); in particular,
Full $+$ SWA has NoPE full-attention global layers. Comparisons among the hybrids
thus share the same positional encoding setup and differ only in the attention mechanism, while
the headline CE is measured against the standard RoPE Full baseline.

We tune the window of Full $+$ SWA over $\{128, 256, 512, 1024, 2048\}$ and choose $512$,
which retains validation loss in our ablations; SW-\bca{} uses the same window
of $512$ for a fair comparison.

\subsection{Diagnostic task: reverse induction}
\label{subsec:revniah}

Induction heads provide a mechanism for in-context retrieval in causal
attention~\citep{olsson2022context}: they perform \emph{induction} ($[A][B] \ldots [A] \to B$),
finding an earlier occurrence of the current context and copying the token after it. Standard
needle-in-a-haystack (NIAH) tests have the key-before-value structure of induction, as in RULER's
needle ``One of the special magic numbers for \emph{K} is: \emph{V}.''~\citep{hsieh2024ruler}:
since \emph{V} follows \emph{K}, the representation of \emph{V} can encode \emph{K}, and a single match
and copy retrieves it. Natural text, however, also states values before their keys (e.g., ``555-0142 is the number for
Dr.\ Patel's office''), following the reverse pattern $[B][A] \ldots [A] \to B$, which requires a
different capability: retrieving the token \emph{before} the match. This is the pattern we call
\emph{reverse induction}.

We hypothesize that standard causal attention and \bca{} take different paths to reverse induction
(\cref{fig:reverse-induction}), and expect \bca{}'s path to be more robust. To test this, we curate a reversed NIAH task that states the value before
its key: ``\emph{V} is one of the special magic numbers for \emph{K}.''

\begin{table}[t]
\centering
\small
\setlength{\tabcolsep}{3.4pt}
\newcommand{\mh}[1]{{\footnotesize #1}}
\begin{tabular}{@{}l cccc @{\hspace{8pt}} cccc@{}}
\toprule
& \multicolumn{4}{c}{\mh{\emph{Key-before-value (induction)}}} & \multicolumn{4}{c}{\mh{\emph{Value-before-key (reverse induction)}}} \\
& \multicolumn{4}{c}{\mh{key before value}} & \multicolumn{4}{c}{\mh{value before key}} \\
\cmidrule(lr){2-5}\cmidrule(lr){6-9}
eval length & \mh{Full} & \mh{Full $+$ SWA} & \mh{\bca{} $+$ SWA} & \mh{\bca{} $+$ SW-\bca{}} &
  \mh{Full} & \mh{Full $+$ SWA} & \mh{\bca{} $+$ SWA} & \mh{\bca{} $+$ SW-\bca{}} \\
\midrule
4K   & \phantom{0}99.8 & 95.6 & \textbf{100.0} & \textbf{100.0} & 98.0 & 31.8 & 98.6 & \textbf{100.0} \\
8K   & \phantom{0}99.6 & 98.6 & \textbf{100.0} & \textbf{100.0} & 98.8 & 21.2 & 97.0 & \phantom{0}\textbf{99.6} \\
32K  & \phantom{0}99.2 & 98.0 & \textbf{100.0} & \textbf{100.0} & 93.2 & \phantom{0}7.6 & 82.0 & \phantom{0}\textbf{99.2} \\
64K  & \phantom{0}97.6 & 92.2 & \textbf{100.0} & \textbf{100.0} & 61.0 & \phantom{0}5.2 & 45.4 & \phantom{0}\textbf{95.2} \\
128K & \phantom{0}63.6 & 72.4 & \phantom{0}98.6 & \phantom{0}\textbf{99.4} & 23.2 & \phantom{0}2.6 & 42.4 & \phantom{0}\textbf{89.2} \\
\bottomrule
\end{tabular}
\caption{\textbf{Forward and reversed needle-in-a-haystack (NIAH) accuracy (\%) from 4K to 128K
context.} Forward uses the standard key-before-value needle; reversed states the value before its
key, with the prompts otherwise identical. All models are after training at 128K
(\cref{appendix:longctx}). Bold marks the best model at each length,
separately for forward and reversed.}
\label{table:reverse-niah}
\end{table}

Specifically, we take RULER's single-needle NIAH prompts at each length and
change only the needle, so each pair of needles shares its haystack,
needle position, key and value. We evaluate the 3.4B models after training at
128K (\cref{subsec:longctx}) from 4K to 128K with greedy decoding, counting a
sample as correct when the first number generated is the value.
\Cref{table:reverse-niah} shows two findings.
\emph{(1) Value-before-key retrieval is hard for standard causal attention.}
Both causal models lose far more accuracy on reversed needles than on
key-before-value ones: Full holds up at short context but falls to $23.2\%$ at 128K, and
Full $+$ SWA drops to $31.8\%$ already at 4K, where it still retrieves
$95.6\%$ of key-before-value needles, so the failure is specific to value-before-key
retrieval rather than retrieval in general. Full $+$ SWA differs from Full in
both its windowed local layers and its NoPE global layers; which of these causes
its drop remains open.
\emph{(2) \bca{} recovers it.} On the same backbone, adding \bca{} to the global
layers raises reversed accuracy by $40$--$76$ points at every length (\bca{} $+$
SWA vs.\ Full $+$ SWA), and \bca{} $+$ SW-\bca{} is the most accurate model on
reversed needles at every length, staying at or above $89\%$. Both \bca{} models
stay near $100\%$ on key-before-value needles up to 128K (Full: $63.6\%$).
A plausible explanation is that one route available to standard causal
attention stores \emph{V} in \emph{K}'s value in advance, before any question
asks for it, so the question reads \emph{V} from \emph{K}'s value. \bca{}
instead gives the question a direct route: \emph{K} enters \emph{V}'s key when
the question arrives, so retrieval is a single match, as in induction.

\subsection{Main results: scaling ladder}
\label{subsec:main}

\begin{figure*}[t]
\centering
\includegraphics[width=\textwidth]{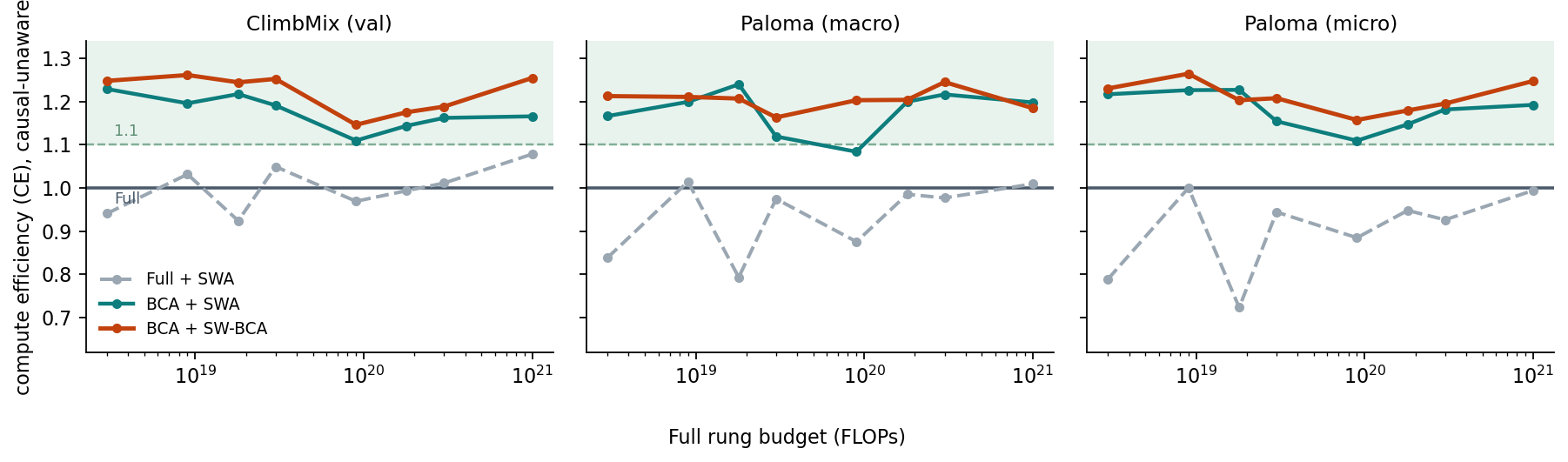}
\caption{\textbf{Compute efficiency vs.\ compute.} CE of each model against
the Full scaling law on ClimbMix and Paloma (macro and micro), at each of the
eight rungs ($3\times10^{18}$--$10^{21}$ FLOPs). The solid line at $1$ is Full.
Full $+$ SWA stays near $1$, while both \bca{} models lie above it at every
rung, with \bca{} $+$ SW-\bca{} highest at most rungs. FLOPs follow the
standard convention~\citep{narayanan2021megatron};
\cref{appendix:flops} reports other FLOPs accounting.}
\label{fig:ce}
\end{figure*}

\begin{figure*}[t]
\centering
\includegraphics[width=\textwidth]{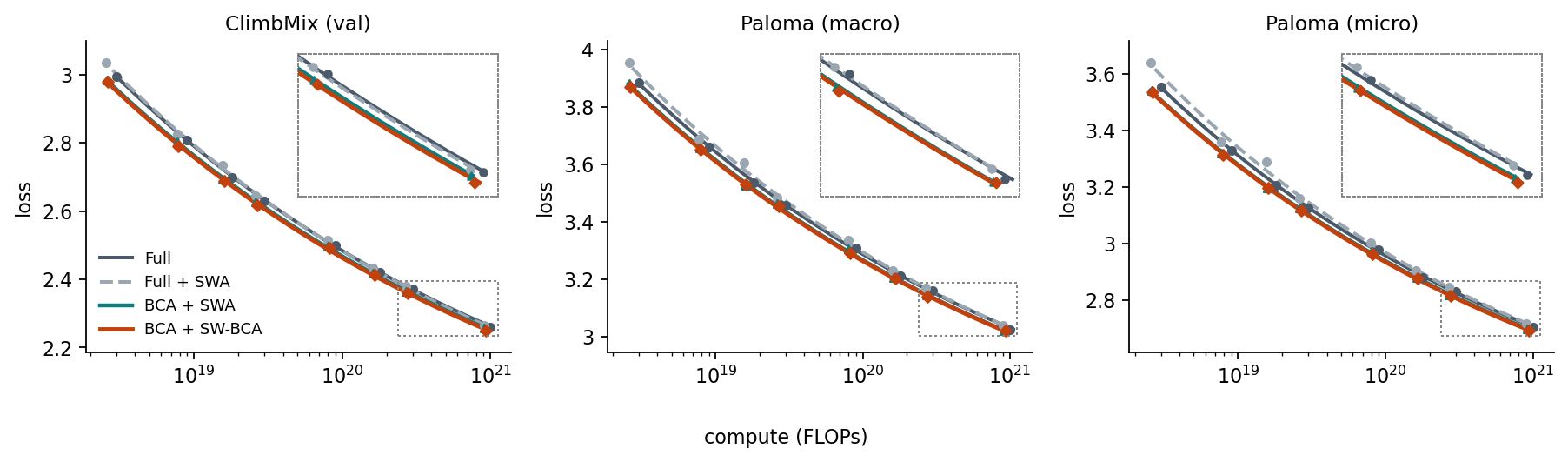}
\caption{\textbf{Loss vs.\ compute.} Fitted compute-optimal scaling laws (curves)
through the measured rungs (markers) on ClimbMix and Paloma (macro and micro),
with each model placed at its own FLOPs. \bca{} $+$ SW-\bca{} reaches the lowest
loss of all four models at almost every rung, and lower loss than Full at every
rung.}
\label{fig:scaling}
\end{figure*}

Both \bca{} variants have higher compute efficiency than Full and Full $+$ SWA at
every rung and on all three metrics, with CE of $1.15$--$1.26$ for
\bca{} $+$ SW-\bca{} (\cref{fig:ce}). The four models
form a sequence of comparisons; only the last two change a single mechanism:
\begin{itemize}
\item \textbf{Full vs.\ Full $+$ SWA} measures the cost of the hybrid backbone
itself---windowing the local layers \emph{and} switching the global layers from
RoPE to NoPE. These changes together do not improve compute efficiency:
Full $+$ SWA stays near or below CE $= 1$, as the compute it saves is offset by a
higher loss.
\item \textbf{Full $+$ SWA vs.\ \bca{} $+$ SWA} isolates the right-context match of \cref{fig:compgraph} on the
global layers: both share the NoPE-global, windowed backbone, differing only in
full attention vs.\ \bca{} there. \bca{} on the global layers raises CE well
above $1$, recovering the loss given up by the backbone and more.
\item \textbf{\bca{} $+$ SWA vs.\ \bca{} $+$ SW-\bca{}} isolates the right context
on the local layers. SW-\bca{} adds a further gain at most rungs.
\end{itemize}
Each mechanism that adds right context pays for its compute, and the gains
persist up to $10^{21}$ FLOPs. \Cref{fig:scaling} shows the same result as loss
vs.\ compute: both \bca{} models reach Full's loss with fewer FLOPs.

\begin{table}[t]
\centering
\small
\begin{tabular}{@{}lcccc@{}}
\toprule
eval length & Full & Full $+$ SWA & \bca{} $+$ SWA & \bca{} $+$ SW-\bca{} \\
\midrule
4K   & 45.5/\textbf{59.5} & 37.5/42.2 & 48.2/53.7 & \textbf{51.6}/59.2 \\
8K   & 15.6/52.7 & 26.3/33.4 & 37.6/46.0 & \textbf{45.3}/\textbf{53.1} \\
32K  & \phantom{0}0.0/44.7 & \phantom{0}5.2/27.2 & 26.4/40.4 & \textbf{27.4}/\textbf{46.1} \\
64K  & \phantom{0}0.0/36.0 & \phantom{0}3.3/25.7 & 15.1/33.8 & \textbf{16.5}/\textbf{41.8} \\
128K & \phantom{0}0.0/19.8 & \phantom{0}3.1/21.0 & \textbf{10.0}/31.9 & \phantom{0}6.6/\textbf{37.9} \\
\bottomrule
\end{tabular}
\caption{\textbf{RULER scores from 4K to 128K context.} Each cell reports
\emph{a}/\emph{b}: \emph{a} is without long-context training (the 3.4B
models, pretrained at 4K), and \emph{b} is after training at 128K
(\cref{appendix:longctx}). Scores are means over 8 generation tasks; higher is
better. Bold marks the best model at each length,
separately for \emph{a} and \emph{b}.}
\label{table:ruler}
\end{table}

\subsection{Long context}
\label{subsec:longctx}

We evaluate long-context ability with RULER~\citep{hsieh2024ruler} (mean over 8
generation tasks) on the 3.4B models, after 4K pretraining and after 128K context lengthening
(\cref{table:ruler}, \cref{appendix:longctx}). Without long-context training,
Full collapses beyond its 4K training context ($15.6$ at 8K, zero from 32K) and
Full $+$ SWA stays below $6$ from 32K, whereas both \bca{} models extrapolate
much further; \bca{} $+$ SW-\bca{} scores $45.3$ at 8K and $27.4$ at 32K. After
training at 128K, \bca{} $+$ SW-\bca{} is best from 8K to 128K, and its lead over
Full grows with length, to $18.1$ points at 128K ($37.9$ vs.\ $19.8$). The benefit of
\bca{} thus grows with context length.

\subsection{Efficiency}
\label{subsec:kernelbench}

\paragraph{\bca{} kernel.}
We benchmark the global \bca{} kernel against the full-attention training
backend, JAX\_FLASH, on H100 with $20$ query and KV heads, head/value width
$128$, and \sla{} dimensions $r = 8$, $m = 32$, keeping $128$K tokens per GPU.
Timings include the shared scan and all input gradients. Across 16K--128K, the
kernel takes $0.93$--$1.11\times$ Full's forward--backward time with
$1.76$--$2.11\times$ its peak GPU memory; at 4K, it takes $1.28\times$ and
$1.14\times$ (\cref{table:kernel:operator}). In the 3.4B \bca{} $+$ SW-\bca{} model, only
$7$ of its $26$ layers use this global kernel; the other $19$ use window-$512$ SW-\bca{}, so
much of this overhead can be diluted in end-to-end training.

\begin{table}[t]
\centering
\small
\setlength{\tabcolsep}{3pt}
\renewcommand{\arraystretch}{1.15}
\captionsetup[subtable]{position=top,skip=4pt}
\begin{subtable}[t]{0.49\linewidth}
  \centering
  \caption{\bca{} kernel}
  \label{table:kernel:operator}
  \begin{tabular*}{\linewidth}{@{\extracolsep{\fill}}lrrr@{}}
  \toprule
  & & \multicolumn{2}{c}{Relative to Full} \\
  \cmidrule(l){3-4}
  Context & Batch/GPU & Time & Peak memory \\
  \midrule
  4K & 32 & 1.28 & 1.14 \\
  16K & 8 & 1.11 & 2.08 \\
  32K & 4 & 1.05 & 2.09 \\
  64K & 2 & 0.93 & 2.11 \\
  128K & 1 & 0.99 & 1.76 \\
  \bottomrule
  \end{tabular*}
\end{subtable}\hfill
\begin{subtable}[t]{0.49\linewidth}
  \centering
  \caption{End-to-end training}
  \label{table:kernel:training}
  \begin{NiceTabular*}{\linewidth}{@{\extracolsep{\fill}}llrr@{}}
  \toprule
  & & \multicolumn{2}{c}{Relative to Full} \\
  \cmidrule(l){3-4}
  Context & Model & Time & Peak memory \\
  \midrule
  4K / 128K & Full & 1.00 & 1.00 \\
  \Hline[dotted,total-width=0pt]
  4K & Full $+$ SWA & 1.07 & 0.96 \\
  & \bca{} $+$ SW-\bca{} & 1.15 & 1.19 \\
  \Hline[dotted,total-width=0pt]
  128K & Full $+$ SWA & 0.34 & 0.93 \\
  & \bca{} $+$ SW-\bca{} & 0.32 & 1.34 \\
  \bottomrule
  \end{NiceTabular*}
\end{subtable}
\caption{\textbf{Kernel and training efficiency on H100.}
Ratios to Full at matched context length and batch size.
(a) MHA forward--backward time and peak GPU memory usage.
(b) Step time and peak GPU memory usage.}
\label{table:kernel}
\end{table}

\paragraph{End-to-end training.}
We time training steps of the 3.4B model on four H100s
(\cref{subsec:app-kernel-impl}). At 4K, both hybrids are within $1.15\times$ of
Full's step time and $1.19\times$ of its peak GPU memory. At 128K,
both hybrids take about a third of Full's step time
(\cref{table:kernel:training}). Relative to Full $+$
SWA on the same backbone, \bca{} $+$ SW-\bca{} trains at comparable speed with more
memory: $1.07\times$ the step time
at 4K and $0.94\times$ at 128K, with $1.24\times$ and $1.44\times$ the peak GPU
memory.

\paragraph{Decoding cache.}
Like standard causal attention, \bca{} decoding is mostly memory-bound, reading
each cache entry once per step, so cache size estimates decoding cost. \bca{}
adds $r + 2m = 72$ values per token and KV head to the key and value, but in \bca{} $+$ SW-\bca{}
only the global layers keep a full-length cache: for the 3.4B models at 128K
context, its cache is $0.35\times$ Full's and $1.28\times$ Full $+$ SWA's
(\cref{appendix:flops}). In grouped-query attention~\citep{ainslie2023gqa}, all
query heads in a KV group share the \sla{} state and key-side features, reducing
the additional state-update work and storage per query head.

\section{Related Work}
\label{section:related}

\paragraph{Bidirectional context in generative models.}
Several model families give a generative model bidirectional context, typically
over a context fixed in advance. Encoder--decoder
models~\citep{vaswani2017attention,raffel2020t5,lewis2020bart,t5gemma2025}
encode a supplied input bidirectionally and decode the output causally, and
prefix-LMs~\citep{dong2019unilm,tay2023ul2} and
fill-in-the-middle~\citep{bavarian2022fim} extend bidirectional attention to a
designated prefix or infill context. In all of them, the tokens being generated
never join the bidirectional context. XLNet~\citep{yang2019xlnet} trains over
permuted factorization orders, so each token learns to use context from both
sides across orders, yet within one order each representation is computed once
and never revised. Masked diffusion language models~\citep{sahoo2024mdlm,nie2025llada}
generate by bidirectional denoising over the sequence. Encoder-only
next-token prediction~\citep{ewer2024entp} contextualizes earlier tokens
by re-encoding the observed prefix at each decoding step, and
sleep~\citep{lee2026sleep} periodically re-encodes only the most recent window,
rewriting its cache. \bca{} uses a
shared state to evaluate contextualized key scores during cached
left-to-right decoding.

\vspace{-3pt}
\paragraph{Linear attention and hybrid models.}
Linear attention~\citep{katharopoulos2020transformers} replaces the softmax with a
kernel feature map, so that attention becomes a recurrence over a fixed-size
state, and linear Transformers are equivalent to fast-weight
programmers~\citep{schlag_linear_2021}. Gating and delta-rule updates make this
state more expressive: GLA~\citep{gla} adds data-dependent decay,
DeltaNet~\citep{yang2024deltanet} and Gated DeltaNet~\citep{yang2024gateddeltanet}
write with the delta rule, and state-space models such as
Mamba~\citep{gu2023mamba} use selective linear recurrences. Hybrid models interleave recurrent layers with softmax
attention~\citep{lieber2024jamba,de2024griffin,ren2024samba}.
Other hybrids pair sliding-window attention with a linear state that
summarizes context outside the window~\citep{arora2025based,rattention}.
\bca{} uses linear attention to encode each key's right context up to
the current query. In SW-\bca{}, that segment lies within the attention
window. One causal scan computes the shared prefix states, and attention
folding incorporates their reads into additional dimensions of
standard attention, rather than a separate recurrent layer. \Cref{subsec:gating} compares the GLA and DeltaNet transitions
within \bca{}.

\vspace{-3pt}
\paragraph{Data-dependent position encodings.}
Several methods let the tokens between a key and a query change their
attention logit. FoX~\citep{lin2025fox} adds the cumulative log of a scalar forget gate to the
logit, Wall Attention~\citep{pai2026wall} decays each channel of the query--key
product, and PaTH~\citep{yang2025path} carries the key through a product of
data-dependent Householder-like transformations, a softmax analogue of
DeltaNet. To compare them, we rewrite all four in one right-context recurrence
(\cref{subsec:app-rc-transitions}). FoX and Wall only reweight an existing key,
by a scalar bias or a per-coordinate rescaling. PaTH transforms the key with
matrices built from later tokens but updates every cached key in place during
decoding. \bca{} instead adds content from later tokens through a separate
\sla{} address, and its diagonal decay keeps the cache append-only. \bca{} adds its term to NoPE or RoPE rather than replacing
the position encoding, so it can be combined with these methods.

\vspace{-3pt}
\paragraph{Test-time training models.}
Test-time training models revise a state as they read. TTT
layers~\citep{sun2024ttt} update the weights of an inner model by gradient steps
on a self-supervised loss, Titans~\citep{behrouz2024titans} adds a neural
long-term memory updated by a surprise-based gradient rule, end-to-end
test-time training~\citep{tandon2025ttt} keeps training a sliding-window
Transformer on its input at inference, and in-place test-time
training~\citep{feng2026inplace} repurposes MLP projections as fast weights.
Nested learning~\citep{behrouz2025nested} and test-time
regression~\citep{wang2025testtimeregression} cast such models as online
optimization over a memory. These updates run forward, compressing the past into
a state that helps predict the future. In \bca{}, later tokens
instead contextualize the keys that earlier tokens present, and its update is a closed-form linear write that keeps the KV cache
append-only.

\vspace{-8pt}
\section{Conclusion}
\label{section:conclusion}

We introduced \bca{}, which conceptually combines bidirectional and standard
causal attention by realizing \emph{bidirectional decoding} natively: earlier
tokens' presented keys incorporate newly observed right context. Attention
folding makes \bca{} standard attention with a few extra dimensions, decoded
with an \emph{append-only} cache in one forward pass per generated token. Across our
compute-optimal ladder, full attention needs $15$--$26\%$ more compute to match
\bca{}'s loss, and \bca{} improves long-context performance on RULER. We also designed a reversed
needle-in-a-haystack task to test \emph{reverse induction}, retrieving a value stated before its key,
on which standard causal attention is less accurate than on the key-before-value format. \bca{} mitigates this gap, consistent with our hypothesis that linking at query
time is more robust than storing in advance.

In this work, we evaluated \bca{} in pretraining and after context lengthening; in
future work, we hope to evaluate it across the full training pipeline (including
post-training), benchmark decoding with a fused kernel, and contextualize values
with the same segmental read.
We believe bidirectional decoding has particular potential in agentic and long-horizon
tasks, which involve both long inputs (e.g., documents, retrieved passages
and tool-call results) and long outputs (e.g., extended reasoning traces). In
such settings, right-context encoding can help a model update its beliefs as
new evidence arrives, reconsider earlier reasoning in light of later steps, and
retrieve earlier content more reliably.

\clearpage
\newpage
\bibliographystyle{assets/plainnat}
\bibliography{paper}

\clearpage
\newpage
\beginappendix
\crefalias{section}{appendix}
\crefalias{subsection}{appendix}

\section{Glossary}
\label{appendix:glossary}

Shared concepts and notation for \cref{section:method,appendix:folding,appendix:kernels}.
Dimensions use the low-rank \sla{} value dimension $m$; the main text's full-rank
plain case is $m=\dk$, $\mB=\mI$. In the derivations and kernels, the right-context
gate $\eta$ (\cref{subsec:localglobal}) is absorbed into the \sla{} values $\vc_s$.
Batch and head indices are suppressed. Matrices are upright bold and vectors
bold italic. Matrix symbols stack per-token vectors; inside kernel block or
group operations they denote the selected rows, and outside them the whole
sequence. Inner products use $\ip{\cdot}{\cdot}$, $\odot$ is the elementwise product, $\otimes$ is the Kronecker
product, and $\mathrm{vec}$ stacks matrix columns.

{\small
\renewcommand{\arraystretch}{1.12}
\begin{longtable}{@{}p{0.18\linewidth} p{0.62\linewidth} p{0.14\linewidth}@{}}
\toprule
symbol/concept & meaning & where \\
\midrule
\endfirsthead
\toprule
symbol/concept & meaning & where \\
\midrule
\endhead
\multicolumn{3}{@{}l}{\emph{Positions and widths}} \\
$n$ & Sequence length. & \cref{subsec:sla} \\
$t,\ i,\ s$ & Query position $t$; key position $i\le t$; right-context position $i<s\le t$. Position $0$ denotes the initial state. & \cref{subsec:sla} \\
$\dk,\ \dv$ & Standard attention query/key width and value/output width. & \cref{subsec:sla} \\
$r,\ m$ & \sla{} key dimension (shared by \sla{} queries) and \sla{} value dimension; $m\le\dk$. & \cref{subsec:gating} \\
$w$ & Local sliding-window width; permitted keys satisfy $t-w<i\le t$. & \cref{subsec:localglobal} \\
\midrule
\multicolumn{3}{@{}l}{\emph{Vectors and states}} \\
$\vq_t,\ \vk_i$ & Standard query and frozen left-context key, in $\R^{\dk}$. & \cref{subsec:sla} \\
$\vv_i,\ \vo_t$ & Standard attention value and output, in $\R^{\dv}$. & \cref{subsec:folding} \\
$\va_i,\ \vb_s$ & \sla{} query issued by token $i$ and \sla{} key of token $s$, in $\R^r$. & \cref{subsec:sla} \\
$\vc_s$ & \sla{} value in $\R^m$. & \cref{subsec:gating} \\
$\mB$ & Learned basis in $\R^{m\times\dk}$ mapping the right-context term to key space. & \cref{subsec:gating} \\
$\tq_t=\mB\vq_t^{\mathrm{raw}}$ & Projected query in $\R^m$, computed from the unrotated query $\vq_t^{\mathrm{raw}}$ (equal to $\vq_t$ on NoPE layers). & \cref{subsec:gating} \\
$\mS_t$ & Prefix state in $\R^{r\times m}$ after token $t$, with $\mS_0=\bm0$. Its recurrence depends on the transition. & \cref{subsec:prefixdiff} \\
$\mS_i^t$ & Segmental state in $\R^{r\times m}$ for the writes in $(i,t]$, with $\mS_i^i=\bm0$. & \cref{subsec:sla} \\
$\vr_i^t$ & Right-context term $(\mS_i^t)\transpose\va_i\in\R^m$. & \cref{subsec:sla} \\
$\vk_i^t$ & Bidirectional key $\vk_i+\mB\transpose\vr_i^t\in\R^{\dk}$. & \cref{subsec:gating} \\
$\vu_t$ & Query-side read $\mS_t\tq_t\in\R^r$. & \cref{subsec:folding} \\
$\vz_i$ & Key-side read $\mS_i\transpose\va_i\in\R^m$, used by the fold. & \cref{subsec:folding} \\
$\hq_t,\ \hk_i$ & Folded query and key whose inner product gives the score; their augmented widths depend on the transition. & \cref{table:folding} \\
\midrule
\multicolumn{3}{@{}l}{\emph{Transitions and gates}} \\
$\valpha_t$ & Applied vector gate in $(0,1]^m$, acting on \sla{} value channels. & \cref{subsec:gating} \\
$\vlambda_t^{\rm raw},\ \vlambda_t$ & Raw and applied nonnegative decay-rate vectors; $\vlambda_t=-\log\valpha_t$. & \cref{subsec:gating} \\
$\vG_t$ & Applied log-transition vector $\log\valpha_t=-\vlambda_t$. & \cref{subsec:gating} \\
$\cumt{i}{t}$ & Cumulative transition over $(i,t]$: an elementwise product of vector gates for GLA, or an ordered matrix product for DeltaNet. Empty products are $\bm1$ or $\mI$. & \cref{appendix:folding} \\
$\bm\Lambda_t$ & Cumulative decay rate $\sum_{s\le t}\vlambda_s\in\R^m$, so $\cumt{i}{t}=\exp(\bm\Lambda_i-\bm\Lambda_t)$. & \cref{subsec:kernels} \\
$\lambda_{\rm cap}$ & Applied decay-rate bound; we use $5$. & \cref{table:bca-hparams} \\
$\eta$ & Right-context gate: learned scalar per KV head controlling right-context strength; it can be absorbed into \sla{} values. & \cref{subsec:localglobal} \\
$\beta_t,\ \ve_t$ & Scalar delta-rule write strength and prediction-error write vector $\ve_t\in\R^m$. & \cref{subsec:app-delta} \\
$\mT_t,\ \mF_t$ & Delta-rule step and prefix transition matrices in $\R^{r\times r}$; $\mF_t=\mT_t\cdots\mT_1$. & \cref{subsec:app-delta} \\
\midrule
\multicolumn{3}{@{}l}{\emph{Matrices and kernel quantities}} \\
$\mQ,\mK,\mV,\mO$ & Standard queries, keys, values and outputs stacked over positions. & \cref{appendix:kernels} \\
$\tQ,\mU,\mA,\mZ$ & Stacked projected queries, query-side reads, \sla{} queries and key-side reads. & \cref{appendix:kernels} \\
$\vX_t,\ \vY_i$ & Query-side and key-side factors satisfying $\cumt{i}{t}=\vX_t\odot\vY_i$; the chosen reference point depends on the computation. & \cref{eq:fold-gla} \\
$\mX,\ \mY$ & Transition-factor matrices for the current query and key ranges. & \cref{appendix:kernels} \\
$h_{t,i},\ \mH$ & Decay term $h_{t,i}=\ip{\cumt{i}{t}\odot\tq_t}{\vz_i}$ and its score-block matrix. The full right-context contribution is $\ip{\vu_t}{\va_i}-h_{t,i}$. & \cref{appendix:kernels} \\
$\mL,\ \mP$ & Unscaled score matrix and causal row-softmax probabilities, with scale $1/\sqrt{\dk}$. & \cref{appendix:kernels} \\
$\mathrm{LSE}_t$ & Full-row log-normalizer $\log\sum_{i\le t}\exp(\mathrm{score}_{t,i}/\sqrt{\dk})$. & \cref{subsec:app-kernel-forward} \\
$\bm\Delta,\ \mathbf D$ & Backward row statistic $\Delta_t=\ip{\mathrm d\vo_t}{\vo_t}$ and gradient of the unscaled score matrix. & \cref{subsec:app-kernel-backward} \\
$\mathrm d,\ \mathrm d^h$ & Loss gradient, and its contribution through the score term $-h$ before backpropagating through the shared scan. & \cref{subsec:app-kernel-backward} \\
$\vxi_t$ & Gradient with respect to the cumulative log-transition $-\bm\Lambda_t$, through $-h$ only; its reverse cumulative sum gives the gate gradients. & \cref{subsec:app-kernel-backward} \\
$\mathrm d\vG^{\rm local}$ & Gate-gradient contribution of pairs inside local backward blocks. & \cref{subsec:app-kernel-backward} \\
$b$ & Intermediate transition boundary, $i\le b\le t$; shared-boundary groups use $i\le b<t$. & \cref{subsec:app-kernel-backward} \\
$\bm\rho_t$ & Local cumulative rate relative to the numerical tile's first position $\ell$: $\sum_{\ell<s\le t}\vlambda_s$, so $\bm\rho_\ell=\bm0$. & \cref{subsec:app-kernel-forward} \\
$c$ & Fixed power-of-two multiplier balancing local transition factors; it is separate from the \sla{} value $\vc_s$. & \cref{subsec:app-kernel-forward} \\
\midrule
\multicolumn{3}{@{}l}{\emph{Computational concepts}} \\
\bca{} & Bidirectional Causal Attention: a key incorporates its observed right context while the attention output remains causal. & \cref{section:method} \\
\sla{} & Segmental linear attention: key $i$ queries the writes in $(i,t]$ to encode its right context for query $t$. & \cref{subsec:sla} \\
Shared-prefix form & Recovering each segmental state from two prefix states and their cumulative transition, so one scan serves all keys. & \cref{subsec:prefixdiff} \\
Numerical tile & Small position range that bounds the cumulative span used in local positive-exponent factors. & \cref{appendix:kernels} \\
Attention tile, local block & $64$- or $128$-token position range (\cref{subsec:app-kernel-impl}) that batches numerical-tile computations in the forward (attention tile) and backward (local block); local blocks use the forward factorization cases. & \cref{appendix:kernels} \\
Shared-boundary group & Separated query and key ranges whose transition factors share one boundary and are reused in batched GEMMs. & \cref{subsec:app-kernel-backward} \\
State checkpoint & Prefix-state snapshot retained at a chunk boundary for block computations and backward evaluation. & \cref{subsec:app-kernel-forward} \\
Attention folding & Expressing the right-context term's contribution as query-side and key-side features in the attention score. & \cref{subsec:folding} \\
Append-only cache & Cache entries are written once; the key presented to a later query can still acquire right context through the folded score. & \cref{subsec:kernels} \\
\bottomrule
\end{longtable}
\addtocounter{table}{-1}
}

\section{Derivation of the folding form}
\label{appendix:folding}

We derive the fold for the three transitions of \cref{subsec:gating}: none
(plain), a vector gate (GLA), and the delta rule (DeltaNet). In each case the
contribution of the right-context term to the score is rewritten as an inner
product of a query-only vector and a key-only vector, so \bca{} remains standard
attention at an augmented head width. The transition determines the
factorization and its width.

Using the shared notation of \cref{appendix:glossary}, the right-context
term contributes to the score as
\begin{equation}
\mathrm{score}_{t,i} = \ip{\vq_t}{\vk_i^{t}}
= \ip{\vq_t}{\vk_i} + \ip{\tq_t}{\vr_i^{t}}.
\end{equation}
This additive-key form is stated in the unrotated setting of global, NoPE
layers. For SW-\bca{}, RoPE applies only to the base match, and the score takes
the form of \cref{eq:gate-score}.
The plain and vector-gated folds use the query-side read $\vu_t$ and the key-side
read $\vz_i$; the delta rule needs richer, matrix-valued features
(\cref{subsec:app-delta}).

\subsection{Plain (non-gated)}
\label{subsec:app-plain}

Without gating, $\mS_t = \mS_{t-1} + \vb_t \vc_t\transpose$, and the segmental
state is a plain difference of prefix states, $\mS_i^{t} = \mS_t - \mS_i$. The
contribution of $\vr_i^{t}$ to the score splits into a query part and a key part:
\begin{equation}
\ip{\tq_t}{\vr_i^{t}}
= \va_i\transpose \mS_t \tq_t - \va_i\transpose \mS_i \tq_t
= \ip{\va_i}{\vu_t} - \ip{\vz_i}{\mB \vq_t}
= \ip{\va_i}{\vu_t} - \ip{\mB\transpose \vz_i}{\vq_t} .
\end{equation}
The second term depends on $t$ only through $\vq_t$, so it is subtracted from
the key once, when token $i$ is written. The folded query and key are
\begin{equation}
\hq_t = [\,\vq_t \,;\, \vu_t\,], \qquad
\hk_i = [\,\vk_i - \mB\transpose \vz_i \,;\, \va_i\,] \in \R^{\dk + r},
\qquad \mathrm{score}_{t,i} = \ip{\hq_t}{\hk_i}.
\end{equation}
The softmax scale stays $1/\sqrt{\dk}$, so
$\vc = \bm{0}$ (hence $\vu = \bm{0}$ and $\vz = \bm{0}$) recovers full
attention exactly.

\subsection{Vector gate (GLA)}
\label{subsec:app-gla}

\paragraph{Transitions.}
Each token applies a diagonal transition $\diag(\valpha_t)$, one entry per
value channel. The cumulative transition $\cumt{i}{t}$ excludes the key's
own gate because a token decays the state before it writes. It splits at any
intermediate boundary:
$\cumt{i}{t} = \cumt{i}{b} \odot \cumt{b}{t}$ for $i \le b \le t$.

\paragraph{Decayed prefix difference.}
The state update is $\mS_t = \mS_{t-1} \diag(\valpha_t) + \vb_t \vc_t\transpose$,
so $\mS_t = \sum_{s \le t} \vb_s \vc_s\transpose \diag(\cumt{s}{t})$. The
segmental state is a decayed difference of the same prefix states,
\begin{equation}
\mS_i^{t} = \sum_{i < s \le t} \vb_s \vc_s\transpose \diag(\cumt{s}{t})
= \mS_t - \mS_i \diag(\cumt{i}{t}),
\end{equation}
and $\vr_i^{t} = \mS_t\transpose \va_i - \vz_i \odot \cumt{i}{t}$, with
$\vr_i^{i} = \bm{0}$. Its contribution to the score is
\begin{equation}
\ip{\tq_t}{\vr_i^{t}}
= \ip{\va_i}{\vu_t} - \ip{\cumt{i}{t} \odot \tq_t}{\vz_i} .
\end{equation}

\paragraph{Folding.}
The cumulative transition couples query and key, so $\vz_i$ can no longer
be folded into the key. But it is a product, so it factors as
$\cumt{i}{t} = \vX_t \odot \vY_i$ into a query factor $\vX_t$ and a key
factor $\vY_i$; the global choice is $\vX_t = \cumt{0}{t}$ and
$\vY_i = \cumt{0}{i}^{-1}$. The folded query and key gain a third block,
\begin{equation}
\label{eq:app-gla-fold}
\hq_t = [\,\vq_t \,;\, \vu_t \,;\, -\vX_t \odot \tq_t\,], \qquad
\hk_i = [\,\vk_i \,;\, \va_i \,;\, \vY_i \odot \vz_i\,] \in \R^{\dk + r + m},
\qquad \mathrm{score}_{t,i} = \ip{\hq_t}{\hk_i},
\end{equation}
of logical width $\dk + r + m$. Both $\vu_t$ and $\vz_i$ come
from the one prefix state $\mS$.

\paragraph{What the vector gate costs.}
A scalar gate, $\valpha_t = \gamma_t \bm{1}$, needs the same $m$-wide third
block, since a scale that depends on the query position also prevents folding $\vz_i$ into the
key. So the vector gate adds no feature width relative to the scalar-gated
fold. It changes the values in the third block from a broadcast scalar to a
per-channel vector. The remaining costs are per-channel elementwise scaling and
a wider gate projection, one logit per value channel instead of one per head.

\paragraph{Why the gate acts on the \sla{} value dimension.}
The state $\mS_t \in \R^{r \times m}$ has two dimensions: the \sla{} key
dimension $r$, written by $\vb_s$ and read by $\va_i$, and the \sla{} value
dimension $m$, written by $\vc_s$ and read by $\tq_t$. The first right-context
term, $\ip{\va_i}{\vu_t}$, separates wherever the gate acts; the subtracted
term is where the placement matters. On the value dimension, as in \bca{}, the
cumulative transition meets only the query,
\begin{equation*}
\va_i\transpose \mS_i \diag(\cumt{i}{t})\, \tq_t
= \ip{\cumt{i}{t} \odot \tq_t}{\vz_i}, \qquad
\vz_i = \mS_i\transpose \va_i,
\end{equation*}
and since $\vz_i$ depends on $i$ alone, $\cumt{i}{t} = \vX_t \odot \vY_i$
splits it into $m$ features (\cref{eq:app-gla-fold}). On the key dimension, as
in GLA, it meets the key instead,
\begin{equation*}
(\cumt{i}{t} \odot \va_i)\transpose \mS_i \tq_t
= \sum_{j \le r,\, l \le m} (\vY_i \odot \va_i)_j \, (\mS_i)_{jl} \;
(\vX_t)_j \, (\tq_t)_l,
\end{equation*}
where the query factor $\vX_t$ and the query $\tq_t$ index different
dimensions of $\mS_i$, so no $m$-wide product separates them. Separating them
needs one feature per entry of $\mS_i$, $rm$ in total ($256$ rather than $32$
at our sizes). \bca{} therefore gates the value dimension, the opposite of GLA,
and the gate has $m$ channels.

\subsection{Delta rule (DeltaNet)}
\label{subsec:app-delta}

The delta rule writes a prediction error,
$\ve_t = \beta_t(\vc_t - \mS_{t-1}\transpose \vb_t)$ and
$\mS_t = \mS_{t-1} + \vb_t \ve_t\transpose$. This is the affine recurrence
$\mS_t = \mT_t \mS_{t-1} + \beta_t \vb_t \vc_t\transpose$ with the
transition $\mT_t = \mI - \beta_t \vb_t \vb_t\transpose \in
\R^{r \times r}$. The cumulative transition is now a product of non-commuting
matrices, $\cumt{i}{t} = \mT_t \cdots \mT_{i+1}$, and
$\mS_i^{t} = \mS_t - \cumt{i}{t} \mS_i$. The transition acts on the
\sla{} key dimension, which the read contracts with the \sla{} query $\va_i$, so it does
not admit the same $m$-wide transition block as the vector gate. Writing
$\cumt{i}{t} = \mF_t \mF_i^{-1}$, the subtracted term is
$\va_i\transpose \mF_t (\mF_i^{-1} \mS_i) \tq_t$: the query matrix $\mF_t$
sits between two key factors. With column-stacking vectorization, the identity
\begin{equation}
\ip{\mathrm{vec}(\mF_t\transpose) \otimes \tq_t}
   {\va_i \otimes \mathrm{vec}((\mF_i^{-1}\mS_i)\transpose)}
= \va_i\transpose \mF_t (\mF_i^{-1}\mS_i)\tq_t
\end{equation}
gives the third feature block of width $r^2m$, hence a fold of width
$\dk+r+r^2m$. This is a sufficient construction, not a proven minimum. It
requires invertible transitions: $\mT_t$ is invertible precisely when
$1-\beta_t\|\vb_t\|^2\ne0$. For unit-norm \sla{} keys, it becomes singular
at $\beta_t=1$; even invertible steps can produce an ill-conditioned prefix
product. This construction is substantially wider and numerically more
demanding than the vector-gated fold, which motivates our choice in the main
text.

\subsection{Right-context transitions in FoX, Wall, PaTH, and \bca{}}
\label{subsec:app-rc-transitions}

To compare FoX~\citep{lin2025fox}, Wall Attention~\citep{pai2026wall},
PaTH~\citep{yang2025path}, and \bca{},
we rewrite each in one right-context recurrence. Each earlier token $i$ has a fixed
source feature $\va_i$. Each later token $s$ supplies a transition $\mT_s$ and a
write map $\mW_s$, shared by all earlier tokens:
\begin{equation}
\label{eq:app-rc-recurrence}
\vr_i^{i} = \bm{0}, \qquad
\vr_i^{s} = \mT_s \vr_i^{s-1} + \mW_s \va_i, \qquad
\mathrm{score}_{t,i} = \vq_t\transpose \vk_i + \bm{\omega}_t\transpose \vr_i^{t}.
\end{equation}

\begin{table}[ht]
\centering
\small
\renewcommand{\arraystretch}{1.3}
\begin{tabular}{@{}l l l l l@{}}
\toprule
method & fixed source feature $\va_i$ & transition $\mT_s$ & write map $\mW_s$ & readout $\bm{\omega}_t$ \\
\midrule
FoX & constant $1$ & $1$ & $\log f_s$ & $1$ \\
Wall & base key $\vk_i$ & $\diag(\bm{g}_s)$ & $\diag(\bm{g}_s) - \mI$ & $\vq_t$ \\
PaTH & base key $\vk_i$ & $\mathbf{H}_s = \mI - \beta_s \vw_s \vw_s\transpose$ & $\mathbf{H}_s - \mI$ & $\vq_t$ \\
\bca{} & separate learned address $\va_i$ & $\diag(\valpha_s)$ & $\vc_s \vb_s\transpose$ & $\tq_t$ \\
\bottomrule
\end{tabular}
\caption{\textbf{Right-context transitions in FoX, Wall, PaTH, and \bca{}}
(\cref{eq:app-rc-recurrence}). $\bm{g}_s \in (0, 1]^{\dk}$ is Wall's per-channel
decay of the query--key product.}
\label{table:rc-transitions}
\end{table}

For FoX and \bca{}, the rows follow directly from their definitions. For Wall
and PaTH, $\vr_i^{s}$ is the change the method makes to the base key, and adding
$\vk_i$ back recovers their updates. For PaTH,
\begin{equation}
\vk_i + \vr_i^{s} = \mathbf{H}_s \big(\vk_i + \vr_i^{s-1}\big),
\end{equation}
which is PaTH's compounding update; Wall is the same with $\diag(\bm{g}_s)$ in
place of $\mathbf{H}_s$. The four rows thus differ in what later tokens write:
FoX adds a scalar bias, Wall rescales the key's coordinates, PaTH transforms the
key itself, and \bca{} writes separate content, read through its own address
$\va_i$ and decayed on its own. This separation mirrors attention itself. In the
right-context part of a bidirectional attention layer
(\cref{appendix:firstorder}), the earlier token's query plays the role of
$\va_i$, a later token's key that of $\vb_s$, and its value that of $\vc_s$.

\paragraph{Shared-prefix form.}
The recurrence also gives all four a shared-prefix form. Define
$\mathbf{M}_s = \mT_s \mathbf{M}_{s-1} + \mW_s$, with $\mathbf{M}_0 = \bm{0}$. Then
\begin{equation}
\label{eq:app-rc-prefix}
\vr_i^{t} = \big(\mathbf{M}_t - \mT_{i,t} \mathbf{M}_i\big)\, \va_i, \qquad
\mT_{i,t} = \mT_t \cdots \mT_{i+1}.
\end{equation}
For \bca{}, $\mathbf{M}_s = \mS_s\transpose \in \R^{m \times r}$, the transpose of
the prefix state of \cref{subsec:app-gla}.

\paragraph{Identity versus cost.}
\Cref{eq:app-rc-prefix} holds for all four, but it is an algebraic identity,
not an algorithm. The subtracted term depends on both positions through the
cumulative transition $\mT_{i,t}$, so its practical cost is set by how
$\mT_{i,t}$ is evaluated, as for the diagonal and matrix-valued transitions of
\cref{subsec:app-gla,subsec:app-delta}. For FoX, $\mT_{i,t} = 1$, and the term
is a difference of two cumulative log gates. For Wall and \bca{}, $\mT_{i,t}$ is
diagonal and factors into a query factor and a key factor, which for \bca{} gives the
$m$-wide block of \cref{eq:app-gla-fold}, evaluated with local factors
(\cref{appendix:kernels}). For PaTH, $\mT_{i,t}$ is a product of non-commuting
$\dk \times \dk$ matrices, as for the delta rule in \cref{subsec:app-delta}. A
query--key factorization through prefix products would need their inverses,
and for unit-norm $\vw_s$, $\mathbf{H}_s$ is singular at $\beta_s = 1$; even invertible steps can
produce an ill-conditioned prefix. PaTH instead evaluates the
product blockwise in training and updates every cached key in place during
decoding~\citep{yang2025path}.

\section{From bidirectional attention to segmental linear attention}
\label{appendix:firstorder}

We motivate \sla{} by asking how an earlier token's representation changes when
it can attend to later tokens. In the reverse-induction example of
\cref{section:intro}, a bidirectional layer would let the number attend to the
later name, so the name would enter the number's representation and, through it,
the key presented for the number at the next layer. \bca{} takes inspiration
from that path: it learns a compact update that lets the later name contribute
directly to the key presented for the earlier number.

\paragraph{Reference bidirectional model.}
At step $t$, consider a standard bidirectional Transformer over the prefix
$\vx_{\le t}$. It differs from the causal model only in its
\emph{right-context edges}, the attention edges from a position $i$ to a later
position $s > i$.

\paragraph{Right-context correction.}
In one attention layer, hold its queries, keys and values at their causal
values. With $e_{i,s} = \exp(\ip{\vq_i}{\vk_s} / \sqrt{\dk})$, causal
normalizer $\mathcal{Z}_i = \sum_{s \le i} e_{i,s}$, right-context mass
$\mathcal{Z}_i^{\mathrm{right}} = \sum_{i < s \le t} e_{i,s}$ and causal output
$\vo_i$, opening the right-context edges of position $i$ gives exactly
\begin{equation}
\label{eq:fo-split}
\vo_i^{(t)} = \vo_i + \frac{\sum_{i < s \le t} e_{i,s}\,(\vv_s - \vo_i)}
{\mathcal{Z}_i + \mathcal{Z}_i^{\mathrm{right}}}.
\end{equation}
With total mass $\mathcal{Z}_i^{\mathrm{all}} = \mathcal{Z}_i +
\mathcal{Z}_i^{\mathrm{right}}$, the correction is the right-context average of
$\vv_s - \vo_i$, discounted by
$\mathcal{Z}_i^{\mathrm{right}} / \mathcal{Z}_i^{\mathrm{all}} \in [0, 1)$.

\paragraph{From the right-context correction to \bca{}.}
Three steps turn this correction into the right-context term. First, replacing
the denominator by $\mathcal{Z}_i$ makes the correction a sum over later
positions, linear in their weights. Second, with a feature map
$e_{i,s} \approx \ip{\phi(\vq_i)}{\phi(\vk_s)}$, the $\vv_s$ part of this sum
becomes $\sum_{i < s \le t} \ip{\va_i}{\vb_s}\, \vv_s$, with
$\va_i = \phi(\vq_i)/\mathcal{Z}_i$ and $\vb_s = \phi(\vk_s)$. Third, this
update reaches the next layer's key; treating that path as linear and
approximating it by a shared low-rank map $\mB\transpose \mC$, where $\mC$
projects into the \sla{} value space ($\vc_s = \mC \vv_s$) and $\mB$ maps back
into key space, gives $\mB\transpose \vr_i^{t}$ with
$\vr_i^{t} = \sum_{i < s \le t} \ip{\va_i}{\vb_s}\, \vc_s$: the right-context
term. In \bca{}, it is computed from the current layer's own inputs rather than
from the layer below. Its \sla{} keys and values come from causal states, since
the layer's inputs are held at their causal values, and position $t$, which has
no right-context edge, receives no correction. This calculation motivates the
learned \sla{} read that \bca{} adds to each key; across layers, these reads can
compose.

\paragraph{What the form leaves out.}
Each step drops something. The first replaces the denominator: with
$\mu_i = \mathcal{Z}_i^{\mathrm{right}} / \mathcal{Z}_i$, the exact correction of
\cref{eq:fo-split} saturates as $\mu_i/(1+\mu_i)$, whereas the linear form grows
linearly in $\mu_i$. This replacement is what keeps the read linear and
foldable; in \bca{}, the right-context gate $\eta$ (\cref{subsec:localglobal})
stands in for the discount with a learned per-head scale, and the decay further
controls the strength of the learned term. The second approximates the
exponential weights with a feature map and keeps only the $\vv_s$ part of the
numerator, dropping $-\vo_i$. The third treats the path to the next layer's key
as linear and sends the update only there; \bca{} omits the matching update to
the value, and the same read could contextualize values.

\section{Forward and backward kernels}
\label{appendix:kernels}
\suppressfloats[t]

This appendix describes the global vector-gated \bca{} kernel benchmarked in
\cref{table:kernel:operator}. In the training benchmark of
\cref{table:kernel:training}, \bca{} $+$ SW-\bca{} uses global \bca{} on $7$
layers and window-512 SW-\bca{} on the other $19$ layers.
Using the notation of \cref{appendix:glossary} and
the vector-gated fold of \cref{appendix:folding}, one shared scan supplies the query-side read $\vu_t$ and the key-side read $\vz_i$.
Each attention block evaluates the score without forming a bidirectional key
per pair:
\begin{equation}
\label{eq:app-kernel-score}
\mathrm{score}_{t,i} = \ip{\vq_t}{\vk_i} + \ip{\vu_t}{\va_i} - h_{t,i}, \qquad
h_{t,i} = \ip{\cumt{i}{t} \odot \tq_t}{\vz_i},
\end{equation}
where $h_{t,i}$, the decay term, is the third block of the fold
(\cref{eq:app-gla-fold}). Mathematically, it factors through the global prefix
products $\vX_t = \cumt{0}{t}$ and $\vY_i = \cumt{0}{i}^{-1}$
(\cref{subsec:app-gla}), so the folded query and key of \cref{eq:fold-gla}
could be formed once and passed to a standard attention kernel. This is not
numerically safe: $\cumt{0}{t}$ decays exponentially with $t$ and
$\cumt{0}{i}^{-1}$ grows exponentially with $i$, so over long contexts the
factors underflow and overflow even though their product $\cumt{i}{t}$ lies in
$(0, 1]$. The kernel therefore forms the factors locally. Work is tiled at two
scales: attention tiles improve throughput, and $16$-token numerical tiles
bound the exponent range.

\begin{figure}[t]
\centering
\includegraphics[width=\linewidth]{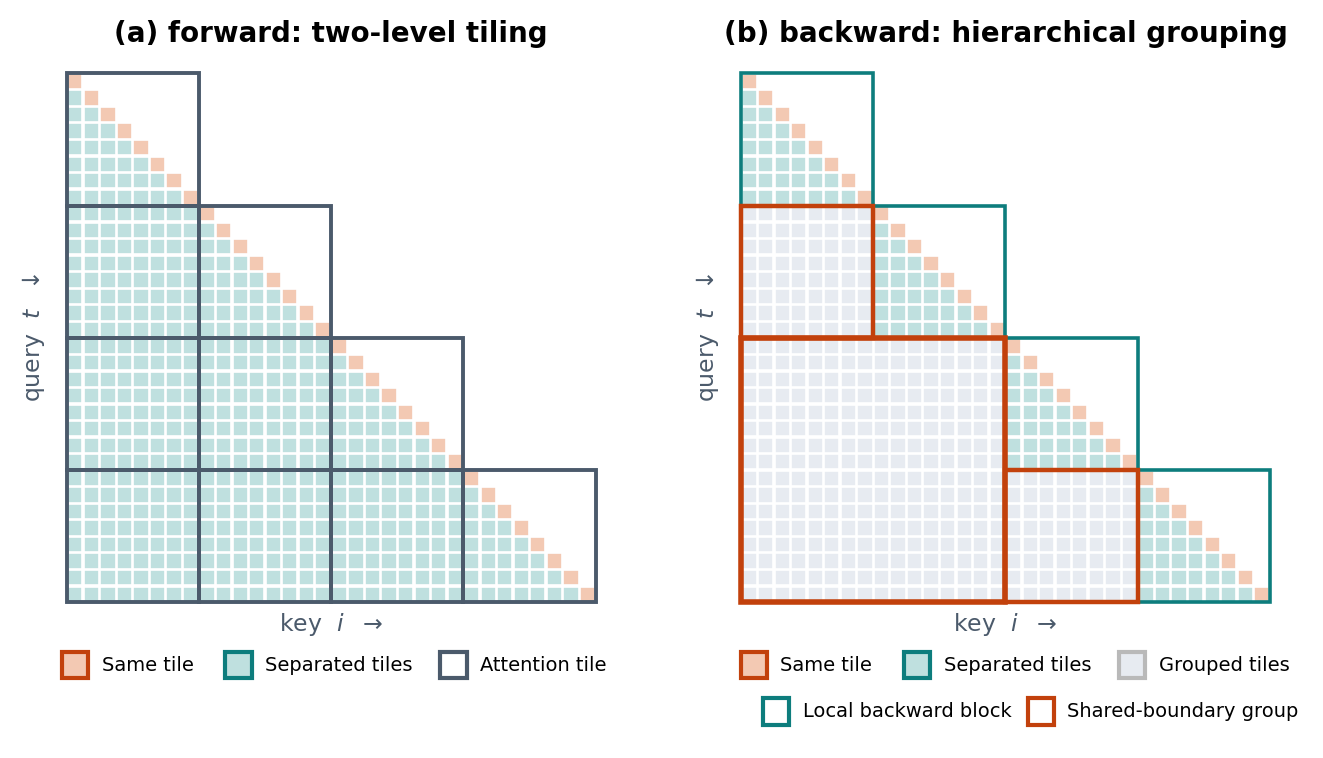}
\caption{\textbf{Two-level forward and hierarchically grouped backward.}
Each square represents a $16\times16$ query--key numerical-tile pair.
The illustrated layout uses $128$-token attention tiles and local backward blocks.
(a) Forward uses same-tile and separated-tile factorizations.
(b) Backward reuses these cases within local blocks and, across blocks,
batches the separated-tile case into shared-boundary groups. Diagonal squares contain only causal pairs.}
\label{fig:kernel}
\end{figure}

\subsection{Forward}
\label{subsec:app-kernel-forward}

The forward (\cref{alg:forward}) runs one chunked scan that stores the state
only at chunk boundaries, following chunked GLA~\citep{gla}. It then
streams over query and key attention tiles with an online softmax, as in
FlashAttention-2~\citep{dao2024flashattention2}, and emits the output and the
log-sum-exp $\mathrm{LSE}$ of each row.

\begin{algorithm}[ht]
\caption{Forward.}
\label{alg:forward}
\begin{algorithmic}[1]
\Require $\mQ, \mK, \mV$; \sla{} queries $\mA$, keys and values; raw decay rates; basis $\mB$
\State cap the rates, $\vlambda_t \gets \lambda_{\mathrm{cap}} \tanh(\vlambda_t^{\rm raw} / \lambda_{\mathrm{cap}})$; project the queries, $\tQ \gets \mQ \mB\transpose$
\State $\mU, \mZ \gets$ one chunked scan over the shared prefix state
\For{each query attention tile, in parallel}
  \State initialize the online-softmax state
  \For{each key attention tile at or before it}
    \State compute $\mH = [h_{t,i}]$ over numerical-tile pairs, using the two factorization cases
    \State $\mL \gets \mQ \mK\transpose + \mU \mA\transpose - \mH$, with the causal mask
    \State update the online softmax with $\mL / \sqrt{\dk}$ and $\mV$
  \EndFor
  \State finalize the tile's output and $\mathrm{LSE}$
\EndFor
\State \Return output $\mO$ and $\mathrm{LSE}$; save $\mU$, $\mZ$, $\mO$, $\mathrm{LSE}$ and the state checkpoints
\end{algorithmic}
\end{algorithm}

The query-side and key-side factors $\mX$ and $\mY$ of $\cumt{i}{t}$ are formed
locally, in one of two numerical cases (\cref{fig:kernel}a), so no global
cumulative rate is ever exponentiated. For a key and a query in
\emph{separated numerical tiles}, $\cumt{i}{t}$ factors through the tile
boundaries into a key-side retention, a gap factor between the tiles and a
query-side retention, each in $(0, 1]$; for each tile pair, the gap factor is
absorbed into the query-side factor $\mX$. For a key and a query in the
\emph{same numerical tile}, we use its local cumulative rates $\bm\rho$ in
the balanced factorization
\begin{equation}
\label{eq:app-kernel-local}
\cumt{i}{t} = \bigl(c\, \exp(-\bm{\rho}_t)\bigr) \odot
\bigl(c^{-1} \exp(\bm{\rho}_i)\bigr),
\end{equation}
where the fixed power-of-two constant $c$ centers both factors. Under the rate
cap, the $16$-token tile bounds $\bm{\rho}$, so both factors have bounded
magnitude. In either case, the decay terms of a numerical-tile pair form
$(\tQ \odot \mX)(\mZ \odot \mY)\transpose$.

\subsection{Backward}
\label{subsec:app-kernel-backward}

The backward (\cref{alg:backward}) treats three regions of the causal matrix
(\cref{fig:kernel}b). Within each local block, pairs in the same
numerical tile and pairs in separated tiles reuse the two forward cases. Pairs
across local blocks are processed in shared-boundary groups, through the
identity
\begin{equation}
\label{eq:app-kernel-boundary}
\cumt{i}{t} = \cumt{i}{b} \odot \cumt{b}{t}, \qquad i \le b < t.
\end{equation}
Both factors are retentions in $(0, 1]$. Each query's factor is reused across
the group's keys, and each key's factor across its queries. Recursive halving
places the boundaries $b$ so that
every pair across local blocks belongs to exactly one group, and each group is
evaluated with batched GEMMs over the augmented operands
$[\mU \,|\, -\tQ \odot \mX]$ and $[\mA \,|\, \mZ \odot \mY]$. Probabilities are
reconstructed from the saved $\mathrm{LSE}$. The local blocks contribute their
own gate gradient $\mathrm{d}\vG^{\mathrm{local}}$. For the groups, the endpoints
$\vxi_t = \tq_t \odot \mathrm{d}^{h}\tq_t - \vz_t \odot \mathrm{d}^{h}\vz_t$
are the gradients with respect to the cumulative log-transition
$-\bm\Lambda_t$, through $-h$ only; a reverse cumulative sum turns them into
gradients of the per-step log-transitions $\vG_t$, which are added once to
$\mathrm{d}\vG^{\mathrm{local}}$. The
scan's backward then adds the gradients through the state.

\begin{algorithm}[ht]
\caption{Backward.}
\label{alg:backward}
\begin{algorithmic}[1]
\Require forward inputs; saved $\mU$, $\mZ$, $\mO$, $\mathrm{LSE}$ and state checkpoints; output gradient $\mathrm{d}\mO$
\State $\bm{\Delta} \gets \mathrm{rowsum}(\mO \odot \mathrm{d}\mO)$
\State differentiate the pairs within each local block, using the two factorization cases; record their gate gradient $\mathrm{d}\vG^{\mathrm{local}}$
\State initialize group endpoints $\vxi_t \gets \bm0$
\For{each shared-boundary group, with boundary $b$}
  \State $\mX \gets \cumt{b}{t}$ for the group's queries; $\mY \gets \cumt{i}{b}$ for its keys \Comment{in $(0, 1]$}
  \State $\mL \gets \mQ \mK\transpose + [\mU \,|\, -\tQ \odot \mX]\,[\mA \,|\, \mZ \odot \mY]\transpose$ \Comment{batched GEMMs}
  \State $\mP \gets \exp(\mL / \sqrt{\dk} - \mathrm{LSE})$
  \State $\mathbf{D} \gets \mP \odot (\mathrm{d}\mO\, \mV\transpose - \bm{\Delta}) / \sqrt{\dk}$
  \State accumulate input gradients and transition-term endpoints $\vxi_t$ (from $\mathrm{d}^{h}\tQ$, $\mathrm{d}^{h}\mZ$)
\EndFor
\State $\mathrm{d}\vG \gets \mathrm{d}\vG^{\mathrm{local}} + {}$reverse cumulative sum of $\{\vxi_t\}$
\State backpropagate $\mathrm{d}\mU$ and $\mathrm{d}\mZ$ through the scan, then through the projection and the rate cap
\State \Return gradients of the forward inputs
\end{algorithmic}
\end{algorithm}

\FloatBarrier
\subsection{Implementation details}
\label{subsec:app-kernel-impl}

\paragraph{Precision.}
The benchmarked implementation retains FP32 state checkpoints, state
accumulation, gate arithmetic, softmax statistics and gradient accumulation.
Wide, width-$\dk$ products use BF16 operands with FP32 accumulation. Narrow
right-context products are evaluated from FP32 operands, including residual
decompositions into BF16 components with FP32 accumulation.

\paragraph{Training benchmark.}
For \cref{table:kernel:training}, each step processes $524{,}288$ ClimbMix tokens
from fresh weights. Each GPU processes $32$ sequences at 4K and one at 128K in one
pass per step, with evaluation and checkpoint writes disabled.

\paragraph{Scheduling.}
The forward uses $64$-token attention tiles at 4K and $128$-token
tiles at longer contexts.
The \bca{} kernel batches independent backward computations for throughput
within a workspace budget. The forward pass can process the full batch, and
the backward pass can process groups of sequences separately and reuse
workspace between groups. Group sizes are tuned to the hardware and input
shape. In the training benchmark, the kernel also fuses score reconstruction
with probability and score-gradient formation and separates the diagonal startup from the main
forward loop to reduce memory traffic and scheduling overhead.

\section{Scaling ladder}
\label{appendix:ladder}

\Cref{table:ladder} lists the dense ladder of \cref{subsec:setup}, taken from
Delphi~\citep{held2026delphi}. All rungs use the Qwen3 architecture with sequence
length $4{,}096$, a vocabulary of $128{,}256$ tokens, query/key width $128$
(heads $=$ hidden$/128$), a $4\times$ SwiGLU MLP, and depth
$\mathrm{round}(D / (64 + 4\log_2 D - 9))$ for hidden size $D$. The optimizer is
AdamH on projection matrices and Adam on the remaining parameters, with peak
learning rates set by Delphi's transfer rule from a reference model: the AdamH
rate scales as $\sqrt{B}\,T^{-0.3}$ and the Adam rate as $\sqrt{B/T}$ for batch
$B$ and token horizon $T$, both capped at $0.01$. Rungs up to $3\times10^{20}$
are Delphi's IsoFLOP optima; the $10^{21}$ rung is its scaling-law-optimal
run. Each \bca{} model reuses its rung's configuration and step count unchanged;
the right-context projections add a small number of parameters, and their
compute is charged in every FLOP count (\cref{appendix:flops}).

\begin{table}[h]
\centering
\small
\begin{tabular}{@{}rrrrrrrrcc@{}}
\toprule
FLOPs & params & layers & hidden & heads & batch & steps & tokens & AdamH LR & Adam LR \\
\midrule
$3.0\times10^{18}$ & 447M & 11 & 1024 & 8 & 8 & 37{,}335 & 1.2B & $2.76\times10^{-3}$ & $3.32\times10^{-4}$ \\
$9.0\times10^{18}$ & 550M & 12 & 1152 & 9 & 16 & 44{,}317 & 2.9B & $3.01\times10^{-3}$ & $3.04\times10^{-4}$ \\
$1.8\times10^{19}$ & 837M & 15 & 1408 & 11 & 16 & 55{,}125 & 3.6B & $2.82\times10^{-3}$ & $2.73\times10^{-4}$ \\
$3.0\times10^{19}$ & 998M & 16 & 1536 & 12 & 32 & 38{,}014 & 5.0B & $3.62\times10^{-3}$ & $3.29\times10^{-4}$ \\
$9.0\times10^{19}$ & 1.38B & 18 & 1792 & 14 & 64 & 40{,}283 & 10.6B & $4.09\times10^{-3}$ & $3.19\times10^{-4}$ \\
$1.8\times10^{20}$ & 1.93B & 21 & 2048 & 16 & 64 & 56{,}477 & 14.8B & $3.69\times10^{-3}$ & $2.70\times10^{-4}$ \\
$3.0\times10^{20}$ & 2.54B & 23 & 2304 & 18 & 128 & 35{,}510 & 18.6B & $4.88\times10^{-3}$ & $3.40\times10^{-4}$ \\
$1.0\times10^{21}$ & 3.38B & 26 & 2560 & 20 & 512 & 22{,}057 & 46.3B & $7.43\times10^{-3}$ & $4.31\times10^{-4}$ \\
\bottomrule
\end{tabular}
\caption{\textbf{Dense scaling ladder.} Parameters include embeddings; batch is
in sequences of $4{,}096$ tokens. Learning rates are peak values.}
\label{table:ladder}
\end{table}

\paragraph{\bca{} hyperparameters.}
\Cref{table:bca-hparams} lists the \bca{} settings shared by every rung and both
\bca{} models; they add no tuning per rung.

\begin{table}[h]
\centering
\small
\renewcommand{\arraystretch}{1.2}
\begin{tabular}{@{}l l@{}}
\toprule
setting & value \\
\midrule
\sla{} key dimension $r$ & $8$ \\
\sla{} value dimension $m$ & $32$ (head width $\dk = 128$) \\
\sla{} query and key feature map & softmax over the \sla{} key dimension \\
transition & vector gate, one decay per \sla{} value channel \\
raw decay rate & $\vlambda_t^{\mathrm{raw}} = \exp(A_h)\,\mathrm{softplus}(\bm{\ell}_t + \bm{\delta})$, $A_h$ per head, $\bm{\delta}$ per channel \\
initial head scale & $e^{A_h}$ log-uniform in $[1, 4]$ per head \\
initial base half-lives, global & at $\bm{\ell}_t = \bm{0}$, log-uniform in $[256, 4096]$ tokens per head and channel \\
initial base half-lives, SW-\bca{} & at $\bm{\ell}_t = \bm{0}$, the same band scaled by $w/n$, i.e.\ $[32, 512]$ tokens \\
decay-rate cap & applied rate $\vlambda_t = \lambda_{\mathrm{cap}} \tanh(\vlambda_t^{\mathrm{raw}} / \lambda_{\mathrm{cap}})$, $\lambda_{\mathrm{cap}} = 5$; $\valpha_t = \exp(-\vlambda_t)$ \\
right-context gate & $\eta = 0.5\,\sigma(\theta)$ per KV head, scaling the \sla{} values; $\eta = 0.02$ at init \\
layer layout & every fourth layer is global; the rest are local \\
global layers & \bca{}, no positional encoding \\
local layers & window $w = 512$, RoPE on $\vq_t$ and $\vk_i$; SWA or SW-\bca{} \\
optimizer & AdamH for \sla{} projection matrices; Adam for gate and decay parameters \\
\bottomrule
\end{tabular}
\caption{\textbf{\bca{} hyperparameters.} $n = 4{,}096$ is the training
context. $\bm{\ell}_t \in \R^{m}$ is the per-token decay logit.}
\label{table:bca-hparams}
\end{table}

\paragraph{Half-life.}
The initialization ranges in \cref{table:bca-hparams} are base \emph{half-lives} in tokens, at a zero decay logit $\bm{\ell}_t = \bm{0}$. Each
\sla{} value channel multiplies its state by a per-token decay $\alpha \in (0, 1]$
(a component of $\valpha_t$), so a contribution from $k$ tokens earlier
survives with weight $\alpha^{k} = e^{-\lambda k}$, where $\lambda = -\log \alpha
\ge 0$ is the channel's decay rate. The half-life $t_{1/2}$ is the lag at which
this weight reaches one half, $\alpha^{t_{1/2}} = \tfrac{1}{2}$, so
$t_{1/2} = \ln 2 / \lambda$ and $\lambda = \ln 2 / t_{1/2}$. Half-lives give the decay an
interpretable, length-independent scale: a half-life of $256$ tokens fades
within a paragraph or two, while a half-life of $4{,}096$ tokens---the training
context $n$---still retains half of the oldest token's contribution. Sampling half-lives log-uniformly spreads channels
evenly across these time scales.

For each head $h$ we sample the head scale $e^{A_h}$, and for each channel $c$ a
target half-life $T_{h,c}$; the bias is then chosen to hit that target at zero
logit,
\begin{equation}
\delta_{h,c} = \mathrm{softplus}^{-1}\!\left(\frac{\ln 2}{T_{h,c}\, e^{A_h}}\right).
\end{equation}
So $A_h$ and $\delta_{h,c}$ together set the base decay rate before the cap, and
$\ell_{t,h,c}$ modulates it per token. The projection that produces $\bm{\ell}_t$
has zero-centered random weights, so actual token logits vary from the first
step.

\section{Compute and cache accounting}
\label{appendix:flops}

Compute efficiency depends on how training compute is counted. The main text
uses the default count, in which Delphi's ladder is compute-optimal. For
completeness, this appendix also reports CE under two alternative counts; under
them the rungs are re-priced but not re-optimized. In every count, the number of training tokens $D$ is the
same for all models at a rung, and the Full scaling law is refit in the units of
that count.

\paragraph{Default (no causal discount).}
Training compute is $C = 3 F D$, where $F$ is the forward FLOPs per token: two
FLOPs per multiply--accumulate of every weight matrix, including the output head,
plus the attention products of each layer, counted over $n$ keys per query on
global layers and $w$ keys on local layers, without discounting the causal mask.
For \bca{} models, $F$ also includes the right-context compute of every \bca{}
layer: the \sla{} projections and the prefix-state scan that writes the state and
reads $\vu_t$ and $\vz_i$. The widened folded score is one implementation of the
right-context term and is not charged; charging it would lower CE by about
$0.01$--$0.02$ for \bca{} $+$ SW-\bca{}.

\begin{figure*}[t]
\centering
\includegraphics[width=\textwidth]{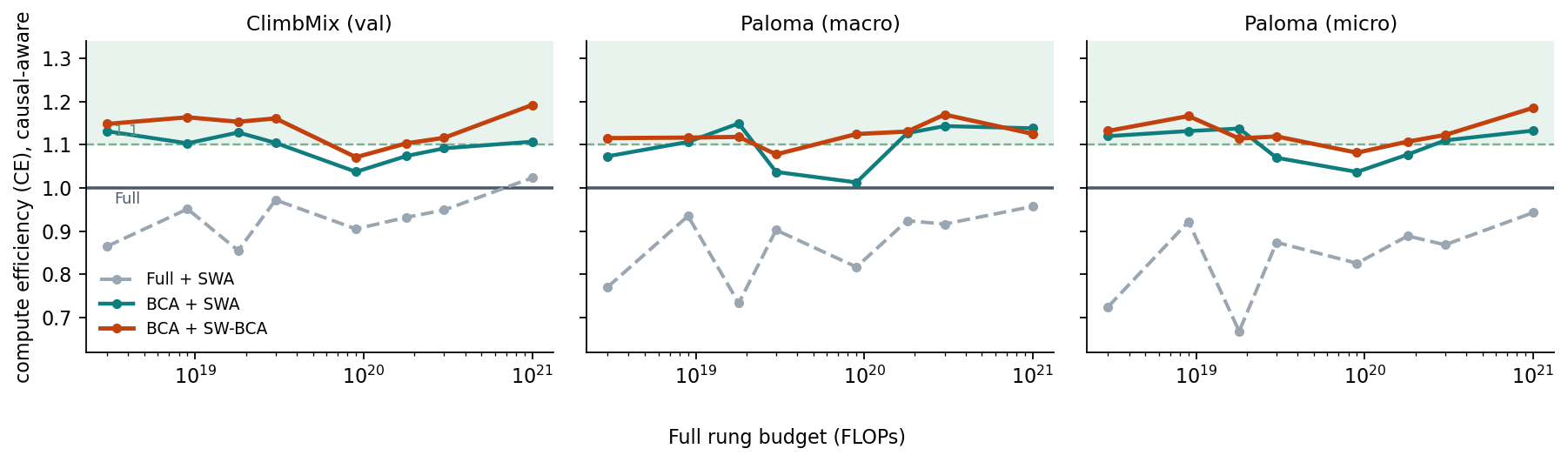}
\caption{\textbf{Compute efficiency vs.\ compute, causal-aware count.} Same
models and metrics as \cref{fig:ce}, with attention charged over the causal
mask: $n/2$ keys per query on global layers, including all layers of Full, and
$w - w^2/(2n) = 480$ on local layers. \bca{} $+$ SW-\bca{} has CE of $1.07$--$1.19$.}
\label{fig:ce_aware}
\end{figure*}

\paragraph{Causal-aware.}
The same count, except that attention is charged over the causal mask: global
layers are charged for $n/2$ keys per query on average, the causal triangle, and
local layers for the mean of $\min(t, w)$, $w - w^2/(2n) = 480$ keys. Attention is then a smaller share of compute and
the window saving is smaller. \bca{} $+$ SW-\bca{} has CE of $1.07$--$1.19$
(\cref{fig:ce_aware}).

\begin{figure*}[t]
\centering
\includegraphics[width=\textwidth]{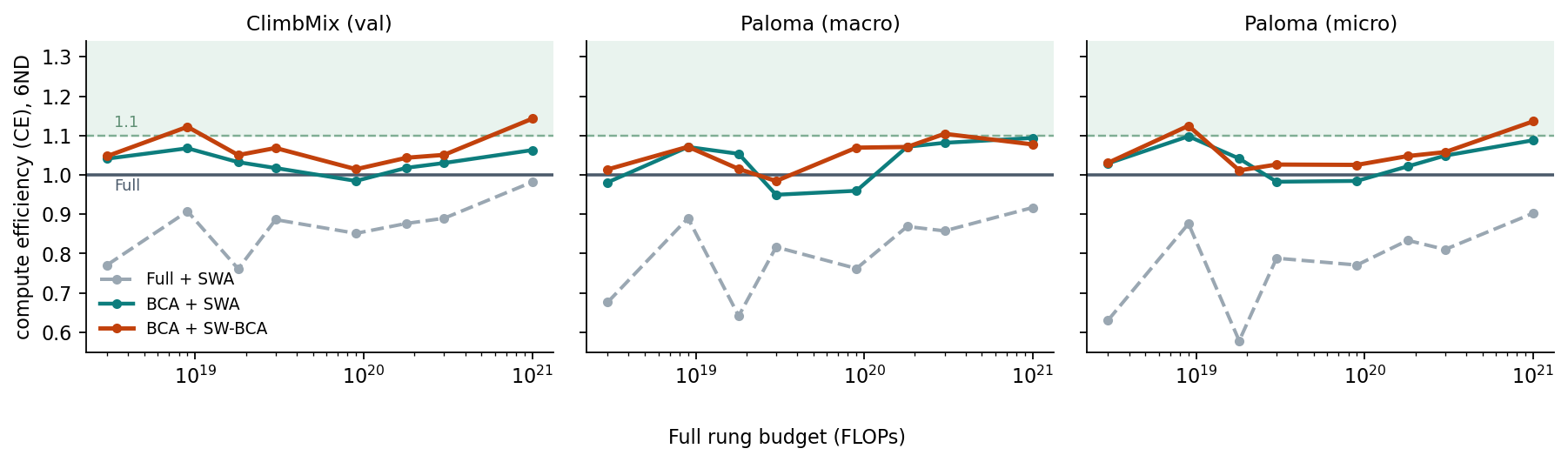}
\caption{\textbf{Compute efficiency vs.\ compute, $6ND$ count.} Same models
and metrics as \cref{fig:ce}, with compute $6ND$ from parameters excluding the token embeddings and output
head, including the \sla{} projections of \bca{} models. Attention, and with it the
window saving, is not counted.}
\label{fig:ce_6nd}
\end{figure*}

\paragraph{6ND.}
Training compute is $C = 6 N D$, with $N$ the parameters excluding both the
token embeddings and the vocabulary output head; for
\bca{} models $N$ includes the \sla{} projections ($+29$M for \bca{} $+$ SWA and
$+109$M for \bca{} $+$ SW-\bca{} at the 3.4B rung). This count ignores attention
altogether, so the window saving is invisible: Full $+$ SWA falls to
$0.58$--$0.98$, and \bca{} $+$ SW-\bca{} has CE of $0.98$--$1.14$
(\cref{fig:ce_6nd}).

As an example of how the counts compare, \bca{} $+$ SW-\bca{} at
$3\times10^{18}$ FLOPs on Paloma macro has CE of $1.21$ under the default count,
$1.12$ causal-aware and $1.01$ under $6ND$.

\paragraph{Decoding cache.}
As for standard causal attention, \bca{} decoding is mostly memory-bound: each
step reads every cache entry once, so cache size estimates decoding cost. Per
sequence, a layer caches one entry per token it can attend to: every token on global
layers and the last $w$ on local layers. Each entry holds $2\dk = 256$ values per
KV head for full attention or SWA, and $2\dk + r + 2m = 328$ for \bca{} or
SW-\bca{} (adding $\va_i$, $\vz_i$ and $\bm\Lambda_i$). The shared state adds a
constant $r \times m$ values per KV head and layer. \Cref{table:cache} gives the
resulting size for the 3.4B models ($7$ global and $19$ local layers),
relative to Full, assuming every entry is stored at one precision; storing
$\bm\Lambda_i$ in FP32 raises the \bca{} rows slightly (e.g., $0.38\times$
instead of $0.35\times$ at 128K).

\begin{table}[h]
\centering
\small
\begin{tabular}{@{}lccccc@{}}
\toprule
model & 4K & 16K & 32K & 64K & 128K \\
\midrule
Full & 1.00 & 1.00 & 1.00 & 1.00 & 1.00 \\
Full $+$ SWA & 0.36 & 0.29 & 0.28 & 0.27 & 0.27 \\
\bca{} $+$ SWA & 0.44 & 0.37 & 0.36 & 0.35 & 0.35 \\
\bca{} $+$ SW-\bca{} & 0.46 & 0.37 & 0.36 & 0.35 & 0.35 \\
\bottomrule
\end{tabular}
\caption{\textbf{Decoding cache size per sequence}, relative to Full, for the
3.4B models ($w = 512$).}
\label{table:cache}
\end{table}

\FloatBarrier
\section{Context lengthening recipe}
\label{appendix:longctx}

The long-context results of \cref{subsec:longctx} extend each model from its
$4$K pretraining context to $128$K ($131{,}072$ tokens). We train only on long
documents from the pretraining corpus, with no short documents mixed back in.

\paragraph{Source and selection.}
We draw from the raw text of ClimbMix~\citep{diao2025climb}, the corpus of the
scaling ladder, so the extension stays in distribution. Keeping every document of
at least $32{,}768$ tokens yields $85{,}589$ documents and $5.34$B tokens.

\paragraph{Packing.}
We pack the kept documents into sequences of $128$K tokens: documents longer
than $128$K are cut into $128$K windows, and shorter pieces are concatenated to fill $128$K sequences. The sequences are then
shuffled, giving $40{,}368$ sequences with $5.29$B tokens.

\paragraph{Training.}
Each model starts from its pretrained 3.4B ladder checkpoint with a fresh
optimizer and trains on $630$ full batches of $64$ sequences of $128$K tokens,
covering $5.28$B tokens ($40{,}320$ of the $40{,}368$ packed sequences), in the
same order for every model. For context lengthening, we raise Full's RoPE base
from $500$K to $8$M; the other models need no change, since their local layers
use a $512$-token window and their global layers use no positional encoding.

\end{document}